\documentclass[11pt]{article}

\usepackage[final]{acl}

\usepackage{times}
\usepackage{latexsym}

\usepackage[T1]{fontenc}
\usepackage[utf8]{inputenc}

\usepackage{microtype}

\usepackage{inconsolata}

\usepackage{graphicx}

\usepackage{multirow}
\usepackage{amssymb}
\usepackage{booktabs}
\usepackage{tabularx}
\usepackage{xcolor}
\usepackage{amsmath}
\usepackage[inline]{enumitem}
\usepackage{algorithm}
\usepackage{algpseudocode}
\usepackage{colortbl}
\usepackage[most]{tcolorbox}
\usepackage{listings}
\usepackage{placeins}
\usepackage{array}

\definecolor{lightblue}{RGB}{219,234,254}

\definecolor{SupportedGreen}{RGB}{46, 125, 50}
\definecolor{SupportedBg}{RGB}{237, 247, 237}
\definecolor{RefutedRed}{RGB}{183, 28, 28}
\definecolor{RefutedBg}{RGB}{253, 237, 237}
\definecolor{AblationAmber}{RGB}{191, 99, 13}
\definecolor{AblationBg}{RGB}{255, 244, 229}
\definecolor{SourceGray}{RGB}{96, 96, 96}

\setlist[itemize]{leftmargin=*}
\setlist[enumerate]{leftmargin=*,label=(\arabic*)}

\newcommand{\OurModel}[1]{\texttt{FinAuditor}}

\newcommand{\ours}{\texttt{FinAuditor}}
\newcommand{\cmark}{\ensuremath{\checkmark}}
\newcommand{\xmark}{\ensuremath{\times}}

\newcommand{\verdictbadge}[2]{%
    \colorbox{#1}{\textcolor{white}{\strut\,\textbf{\footnotesize #2}\,}}%
}

\definecolor{abldown}{RGB}{200,230,201}
\definecolor{ablup}{RGB}{255,205,210}

\definecolor{CoT}{RGB}{70, 130, 180}
\lstdefinestyle{plain}{
    basicstyle=\ttfamily\small,
    breaklines=true,
    breakatwhitespace=true,
    columns=fullflexible,
    keepspaces=true,
    showstringspaces=false,
    upquote=true,
}

\renewcommand{\floatpagefraction}{0.85}
\renewcommand{\dblfloatpagefraction}{0.85}

\title{FinAuditor: A Proactive Traceable Auditor for Assessing Financial Decision Credibility and Report Quality}

\author{
  Tianshi Cai$^{1,}$\thanks{Equal contribution.}, Zimu Wang$^{1,*}$, Xueqing Peng$^{2}$, Sophia Ananiadou$^3$, Jiahuan Pei$^{4,}$\thanks{Corresponding author.}\\
  $^1$University of Liverpool \ \ $^2$The Fin AI \\
  $^3$The University of Manchester \ \ $^4$Vrije Universiteit Amsterdam \\
  \texttt{\{t.cai5,zimu.wang\}@liverpool.ac.uk, xueqing.peng2024@gmail.com} \\
  \texttt{sophia.ananiadou@manchester.ac.uk, j.pei2@vu.nl} \\}

\begin{document}
\maketitle

\begin{abstract}
LLM-as-a-Judge is widely used for financial report assessment, but it often lacks \textit{proactive evidence seeking} and \textit{traceable decision-making}.
We introduce \textbf{FinAuditor}, an agentic auditor that reframes financial report assessment as a proactive, tool-augmented process verification, rather than passive text scoring, with structured trails for evidence retrieved or computed during verification.
Given an investment report, it employs a reasoning loop over three tool interfaces: semantic search over earnings-call transcripts, a sandboxed code interpreter for historical-price analysis, and web search for supplementary external context.
It produces structured verdicts indicating whether each recommendation is evidence-grounded, along with rubric-based quality scores across five dimensions.
We conduct a systematic evaluation on the Earnings2Insights benchmark across five LLM backbones. For all five, FinAuditor yields a higher Spearman correlation with the benchmark team ranking than the corresponding tool-disabled LLM-as-a-Judge baseline, although tool effects vary by backbone. These estimates are based on 12 teams, and the 95\% confidence interval for each FinAuditor ranking correlation includes zero. Our implementation and prompts are publicly released\footnote{\url{https://github.com/youngem/FinAuditor}}.


\end{abstract}

\section{Introduction}

Large language models (LLMs) have shown their strong capabilities in generating sophisticated financial analyses, ranging from earnings-call summaries to investment reports \cite{mukherjee-etal-2022-ectsum,takayanagi-etal-2025-earnings2insights}. Despite these substantial improvements in generated financial content, its trustworthy evaluation remains underexplored. In particular, existing methods provide limited support for assessing whether generated reports are factually grounded, supported by adequate evidence, and capable of substantiating reliable investment decisions.

\begin{figure}
    \centering
    \includegraphics[width=\linewidth]{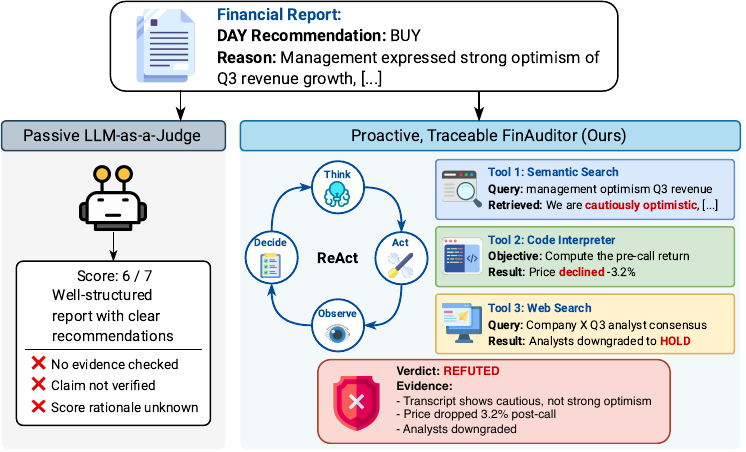}
    \caption{Passive text scoring versus FinAuditor's evidence-seeking workflow. FinAuditor retrieves transcript evidence, computes pre-call price statistics, and consults supplementary web sources before producing a structured verdict. Price statistics provide contextual evidence and do not validate post-call recommendation performance.}
    \label{fig:motivation}
\end{figure}

Existing evaluation approaches include the LLM-as-a-Judge paradigm \cite{goldsack-etal-2025-facts,peng2026herculean}, whose text-only, scalar-scoring form has three key limitations in the financial domain: (1) it lacks proactive evidence grounding across heterogeneous sources such as earnings-call transcripts and market data \cite{wang2026documentlevel,yu2026llmjudges}; (2) it produces only scalar ratings without explicit evidence attribution; and (3) it is sensitive to prompt formulation and rubric design \cite{wang2025assessing,ding2026rubrics}.

More importantly, financial report evaluation is more appropriately framed as a \textit{process verification} problem: whether conclusions are grounded in verifiable evidence, not merely whether prose is fluent \cite{otiefy-alhamzeh-2024-exploring}. This requires active validation against transcripts, numerical data, and market context, with transparency throughout.

To address these requirements, we propose FinAuditor, an agentic auditor that shifts financial report assessment from passive scoring to proactive verification. \autoref{fig:motivation} illustrates this transition from passive text scoring to an evidence-seeking auditing workflow.

Our key contributions are as follows:
\begin{itemize}
    \item We introduce FinAuditor, a proactive, traceable, agentic auditing framework for AI-generated investment reports, integrating transcript retrieval, sandboxed numerical analysis, and external web search through a unified ReAct loop with structured evidence trails.   
    \item We design a 26-item rubric evaluation protocol that combines general text-evaluation criteria with finance-oriented criteria inspired by CFA and FINRA guidance.
    \item We conduct a systematic evaluation across five LLM backbones on the Earnings2Insights benchmark. All five FinAuditor configurations yield positive Spearman correlations with the Earnings2Insights team ranking. Tool effects and absolute performance vary substantially by backbone. Given the 12-team evaluation scale, we interpret these results as preliminary benchmark-specific evidence rather than statistically established superiority.
\end{itemize}


\section{Methodology}
\label{sec:method}

We present FinAuditor, an agentic auditor that operationalizes the shift from passive text scoring to proactive process verification. We formalize the auditing task (\S\ref{sec:task}) and describe the four-stage framework (\S\ref{sec:framework}).

\begin{figure*}[t]
    \centering
    \includegraphics[width=\textwidth]{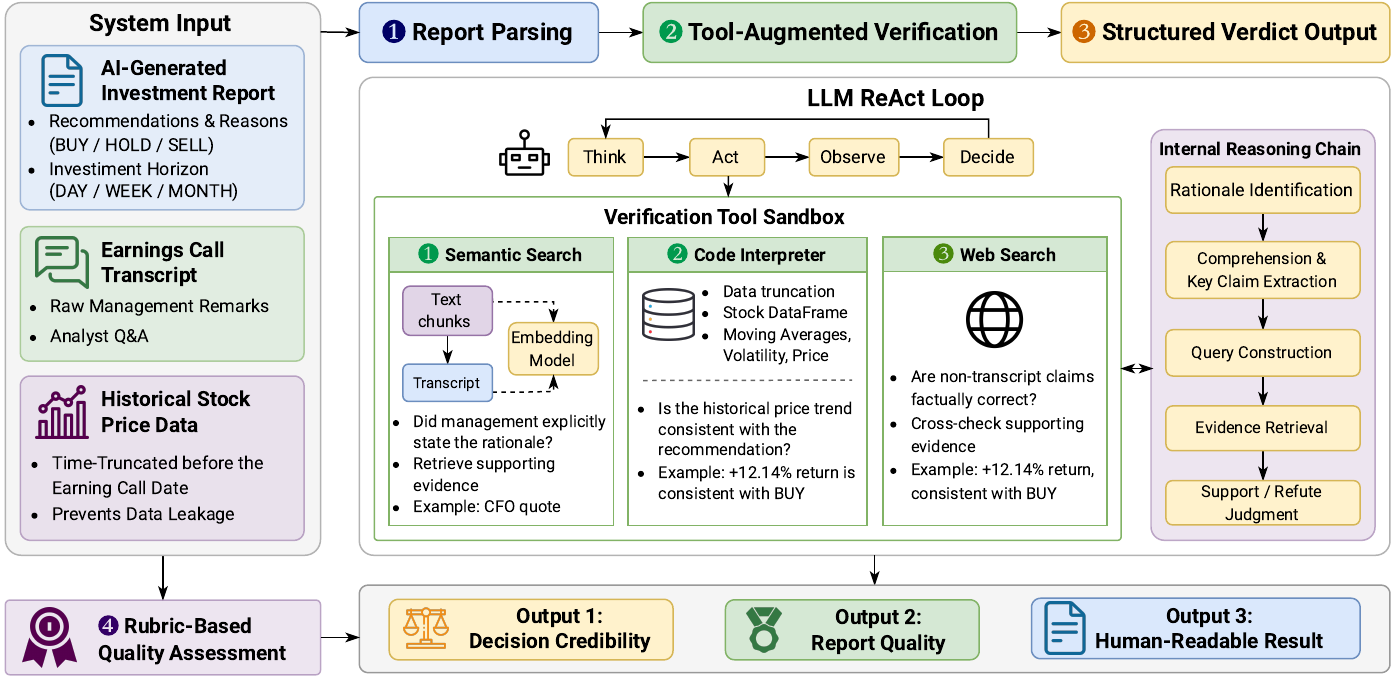}
    \caption{System overview of FinAuditor. The system takes an AI investment report, earnings-call transcript, and historical stock data as input. It parses horizon-specific recommendations, seeks evidence for selected claims in each rationale through a ReAct loop with transcript retrieval, sandboxed price analysis, and web search, and produces traceable per-horizon credibility verdicts and rubric-based quality scores.}
    \label{fig:overview}
\end{figure*}

\subsection{Task Formulation}
\label{sec:task}

In the Earnings2Insights setting~\citep{takayanagi-etal-2025-earnings2insights}, each AI-generated investment report $r$ is paired with an earnings call transcript $t$ containing raw management remarks and analyst Q\&A. The report contains judgments for $\tau \in \mathcal{T}
=\{\texttt{DAY},\texttt{WEEK},\texttt{MONTH}\}$.

We use historical stock prices $p$ to complete the system input. We truncate prices strictly before the earnings call and use them only as pre-call evidence. For each horizon, FinAuditor extracts a recommendation $d_\tau \in \{\texttt{BUY},\texttt{SELL},\texttt{HOLD}\}$ and rationale $\rho_\tau$. In addition, it outputs a credibility verdict $v_\tau(\text{label}_\tau,c_\tau,E_\tau)$ for each horizon, where $\text{label}_\tau \in \{\texttt{SUPPORTED},\texttt{REFUTED},\texttt{INCONCLUSIVE}\}$, $c_\tau$ is a confidence level, and $E_\tau$ is the evidence trail; it also outputs a five-dimensional quality vector $\mathbf{s}\in[1,7]^5$. Thus, while Earnings2Insights studies \emph{generation} of investment reports, we study \emph{evidence-based, traceable evaluation}.

\subsection{The FinAuditor Framework}
\label{sec:framework}

As illustrated in \autoref{fig:overview}, FinAuditor processes each report through four stages: report parsing, tool-augmented verification, structured verdict output, and rubric-based quality assessment. The credibility track and the quality track share the same input but are kept decoupled, so that a well-presented yet unsupported report and a correct yet illegible report are not conflated.

\subsubsection{Report Parsing}
\label{sec:parsing}

The parser decomposes the input report into per-horizon triples
\begin{equation}
f_\text{parse}(r) = \big\{(d_\tau,\, \rho_\tau,\, \sigma_\tau)\big\}_{\tau \in \mathcal{T}},
\end{equation}
where $\rho_\tau$ is the rationale text extracted verbatim, $\sigma_\tau$ is a concise summary under 150 words, and $d_\tau$ defaults to \texttt{HOLD} when no explicit recommendation is given for horizon $\tau$.

\subsubsection{Tool-Augmented Verification}
\label{sec:verification}

For each horizon $\tau$, the agent runs a ReAct reasoning loop~\citep{yao2023react} for up to $K=15$ rounds (implementation-enforced). Figure~\ref{fig:overview} traces the internal reasoning chain from $\rho_\tau$ to a verdict. The think step begins with rationale identification and proceeds to comprehension and key claim extraction. The selected claim guides query construction in the act step and evidence retrieval in the observe step, which yields a passage or numerical result $e_k$. In the decide step, the agent judges whether the evidence supports or refutes the claim. It returns to the think step to seek more evidence or issues a verdict of \texttt{SUPPORTED}, \texttt{REFUTED}, or \texttt{INCONCLUSIVE}. The agent must invoke at least one tool before deciding; if no tool is called, the verdict defaults to \texttt{Inconclusive}. Claim selection, evidence sufficiency judgment, stopping decisions, and confidence estimation are LLM-mediated and not hard-coded. The full algorithm is in \autoref{app:algorithm}.

The verification tool sandbox groups three tools. \emph{Semantic search} retrieves passages on statements attributed to management using a sentence-transformer embedding model and overlapping 3{,}000-character transcript chunks from the transcript.  \emph{Code interpreter} runs sandboxed Python on a DataFrame of historical prices truncated strictly before the earnings call. It checks pre-call numerical claims and computes contextual statistics such as moving averages and volatility. These prices cannot validate post-call performance. \emph{Web search} retrieves supplementary market context absent from the transcript. The experiments did not retain frozen web snapshots. Verification formulas appear in \autoref{app:formulas}.

\subsubsection{Structured Verdict Output}
\label{sec:verdict}

To enable quantitative comparison against benchmark reference labels, we deterministically map the credibility verdict $v_\tau$ and the report's original recommendation $d_\tau$ to a benchmark-oriented derived decision $d_{\text{sys}}^{(\tau)}$. Let $\phi: \{\texttt{BUY}, \texttt{HOLD}, \texttt{SELL}\} \rightarrow \{+1, 0, -1\}$ and $\psi: \{\texttt{SUPPORTED}, \texttt{INCONCLUSIVE}, \texttt{REFUTED}\} \rightarrow \{+1, 0, -1\}$. The derived decision is computed as
\begin{equation}
d_{\text{sys}}^{(\tau)} = \phi^{-1}\big(\phi(d_\tau) \cdot \psi(\text{label}_\tau)\big).
\end{equation}
Under this mapping, \texttt{SUPPORTED} preserves the report direction, \texttt{Inconclusive} collapses to \texttt{HOLD}, and \texttt{REFUTED} flips \texttt{BUY} to \texttt{SELL} or vice versa. Importantly, \texttt{REFUTED} indicates only that the submitted rationale does not adequately support its recommendation; it does not constitute evidence that the opposite direction is correct. The flip is a benchmark-construction convention, not an auditing conclusion. Original \texttt{HOLD} recommendations remain \texttt{HOLD} under all verdicts, because the auditor's role is to verify existing claims rather than to invent new directional advice. We compute three-class (\texttt{BUY}/\texttt{HOLD}/\texttt{SELL}) agreement against benchmark annotator decisions; \texttt{INCONCLUSIVE} is treated as \texttt{HOLD} in this metric.

\subsubsection{Rubric-based Quality Assessment}
\label{sec:rubrics_methodology}

In parallel with credibility auditing, FinAuditor evaluates report quality through a 26-item checklist organized along five quality dimensions: Clarity, Logic, Persuasiveness, Readability, and Usefulness, with 6, 5, 5, 5, and 5 items respectively. The checklist combines general text-evaluation criteria adapted from prior summarization and checklist-evaluation work~\citep{fabbri-etal-2021-summeval,lee-etal-2025-checkeval} with finance-oriented criteria inspired by selected CFA Institute and FINRA guidance. Items concerning risk disclosure, assumption disclosure, suitability, forward-looking reasoning, and balanced treatment of evidence draw on CFA Standards 
V(A)\footnote{\url{https://www.cfainstitute.org/standards/professionals/code-ethics-standards/standards-of-practice-v-a}}, V(B)\footnote{\url{https://www.cfainstitute.org/en/ethics-standards/ethics/code-of-ethics-standards-of-conduct-guidance/standards-of-practice-V-B}}, and III(C)\footnote{\url{https://www.cfainstitute.org/standards/professionals/code-ethics-standards/standards-of-practice-iii-c}}, and FINRA Rules 2210\footnote{\url{https://www.finra.org/rules-guidance/rulebooks/finra-rules/2210}} and 2111\footnote{\url{https://www.finra.org/rules-guidance/rulebooks/finra-rules/2111}}. The checklist is an engineering evaluation protocol and has not been validated as a professional compliance or financial-audit instrument.

For each item $i$ in dimension $d$, the evaluator must quote up to 30 words of direct evidence from the report, assign a satisfaction score $r_i^{(d)} \in \{0, 1, \ldots, 10\}$ conditional on that evidence, and provide a one-sentence rationale. Missing evidence defaults to 0. Dimension scores are mapped to the 1-7 scale used in Earnings2Insights:
\begin{equation}
\bar{r}_d = \frac{1}{N_d}\sum_{i=1}^{N_d} r_i^{(d)}, \qquad s_d = 1 + \tfrac{6}{10}\,\bar{r}_d,
\end{equation}
The overall report score is then computed as
\begin{equation}
s_\text{overall} = \tfrac{1}{5}\sum_{d=1}^{5} s_d.
\end{equation}
Unlike the binary judgements in CheckEval~\cite{lee-etal-2025-checkeval}, our rubric assigns a graded satisfaction score to each item and requires a supporting evidence quote. Missing evidence defaults to 0; we acknowledge that this can penalize criteria not applicable to a given report's content or format (a limitation of the original scoring protocol). See full checklist in \autoref{sec:rubrics}.

\section{Experimental Setup}

\paragraph{Research Questions.}
We seek to answer two questions:
(\textbf{RQ1}) Can FinAuditor produce mapped decision judgments aligned with Earnings2Insights' annotator decisions at the report level?
We evaluate RQ1 by decision agreement (\autoref{tab:acc_vs_human}) and team-level ranking alignment (\autoref{tab:main_ranking}) with tool ablations (\autoref{tab:ablation_main}) and per-team breakdowns (\autoref{tab:ablation_by_team}) as supplementary analysis.
(\textbf{RQ2}) Can rubric-based quality scores align with benchmark annotator ratings across five dimensions? Results are reported in \autoref{tab:rubrics_with_direct_baseline_full}. Our evaluation therefore comprises three distinct measures: mapped three-class decision agreement, team-level ranking alignment, and report-quality alignment with benchmark annotator ratings. Earnings2Insights does not provide gold labels for individual \texttt{SUPPORTED}, \texttt{REFUTED}, or \texttt{INCONCLUSIVE} verdicts; these measures therefore assess benchmark alignment rather than verdict-level correctness.

\paragraph{Dataset.}
We use Earnings2Insights~\citep{takayanagi-etal-2025-earnings2insights}, which contains AI-generated investment reports from 12 participating systems over 64 earnings calls. The released artifacts do not fully reconstruct the reason for every absent team-call pair, which we note as a data-processing limitation. 

Human evaluation was conducted through Prolific. The official protocol recruited 192 native-English annotators from the UK and US, with a prior task-approval rate above 80\%, and assigned three independent annotations to each report. Each annotation includes a Buy, Neutral, or Sell decision and five 1--7 quality ratings. The released dataset contains 2,098 annotation records across 755 reports, with a median of three annotations per report.

We refer to the 12 report-generating systems as teams and to the Prolific participants as annotators throughout the paper. These human decisions and quality ratings, together with the benchmark-reported team scores, serve as reference signals rather than as a professional-auditor gold standard. Dataset comparisons and label distributions are in \autoref{app:dataset_stats}.

\paragraph{Implementation.}
We evaluate FinAuditor with five LLM backbones. The set includes the proprietary GPT-4.1, the mixture-of-experts DeepSeek-V3, Qwen3.5-9B and Qwen3.5-122B-A10B, and the finance-specialized Fin-o1-8B. Semantic search uses all-MiniLM-L6-v2 with overlapping 3{,}000-character chunks. The ReAct loop runs at temperature 0.3 for at most 15 rounds. Historical prices are truncated before each earnings call. Exact model identifiers and providers are provided in \autoref{app:model_details}.

\paragraph{Measurement.}
Our primary evaluation criterion is team-level ranking alignment. For each team $j$, let $\mathcal{P}_j$ denote the set of available report--horizon pairs. To compare FinAuditor outputs with the benchmark reference decisions, we combine each credibility verdict with the report's original recommendation and map the result to a three-class decision. A \textsc{SUPPORTED} verdict preserves the original recommendation, \textsc{INCONCLUSIVE} is mapped to \textsc{Hold}, and \textsc{REFUTED} is converted according to the benchmark-oriented opposite-direction convention. The agreement score for team $j$ is defined as
\begin{equation}
a_j = \frac{1}{|\mathcal{P}_j|} \sum_{(r,\tau)\in\mathcal{P}_j} \mathbb{I}\left[d^{\mathrm{sys}}_{r,\tau}=d^{\mathrm{ref}}_{r,\tau}\right],
\label{eq:team_acc}
\end{equation}
where $d^{\mathrm{sys}}_{r,\tau}$ is the mapped system decision and $d^{\mathrm{ref}}_{r,\tau}$ denotes the annotator decision released for the corresponding report and horizon. Missing horizon pairs from the reports are excluded from both the numerator and denominator.

Let $h_j$ denote the benchmark-reported decision accuracy of team $j$ against realized returns. This score is based on human annotator decisions at the Day, Week, and Month horizons and provides the reference ranking for team-level comparison. It is distinct from the report-level decision agreement above and does not measure the correctness of individual FinAuditor verdicts. We compare the ordering induced  by $\{a_j\}_{j=1}^{12}$ with the reference ordering induced by $\{h_j\}_{j=1}^{12}$ using Spearman's $\rho$, Pearson's $r$, Kendall's $\tau$, and Rank-MSE. For report-quality evaluation, system and annotator scores are first averaged over the available reports for each team, after which team-level correlations are computed separately for each quality dimension.

We additionally report three-class decision agreement as a diagnostic measure. Both \textsc{Inconclusive} system verdicts and neutral benchmark decisions are represented as \textsc{Hold}, and all three decision classes are included in the denominator. A uniformly random three-class predictor therefore has an expected agreement of $1/3 \approx 0.333$. All ranking analyses are based on the 12 participating teams. Bootstrap confidence intervals, permutation tests, and leave-one-team-out sensitivity analyses are reported in Appendix~\ref{app:uncertainty}.

\paragraph{Baselines and Ablations.}
We compare FinAuditor with statistical random baselines, the AutoEval method released with Earnings2Insights, and tool-disabled LLM-as-a-Judge baselines that retain the same structured verdict protocol. For report-quality assessment, DirectScore assigns a score from 1 to 7 to each quality dimension without checklist decomposition. We also include FinGPT-Forecaster~\citep{yang2025fingptopensourcefinanciallarge} and TradingAgents~\citep{xiao2025tradingagentsmultiagentsllmfinancial} as agentic financial baselines.

We further evaluate three tool-removal variants that separately exclude semantic retrieval, code-based numerical analysis, and web search. A zero-shot direct-verdict variant removes both tool access and iterative verification. These ablations compare complete system configurations and are therefore interpreted descriptively. They do not provide causal estimates of the individual contributions of evidence access, iterative reasoning, prompt design, verdict aggregation, or any single tool.

\section{Results}
\label{sec:results}

We organize the results around two research questions. Section~\ref{sec:rq1_results} presents decision credibility judgments, while Section~\ref{sec:rq2_results} presents rubric-based quality assessment.

\subsection{Decision Credibility Judgments (RQ1)}
\label{sec:rq1_results}

\paragraph{Team-Level Ranking Alignment.}
\autoref{tab:main_ranking} reports our primary metric. All five FinAuditor configurations yield positive ranking-alignment point estimates, and three exceed $\rho=0.5$. Qwen3.5-9B achieves $\rho=0.546$, DeepSeek-V3 achieves $\rho=0.512$, and Fin-o1-8B achieves $\rho=0.507$. GPT-4.1 and Qwen3.5-122B yield lower estimates of 0.333 and 0.135, showing substantial backbone-dependent variation. Among the agentic baselines, FinGPT-Forecaster reaches $\rho=0.452$, while TradingAgents yields $\rho=-0.018$. The complete FinAuditor pipeline produces higher Spearman point estimates than the  matched tool-disabled variants for all five backbones, although these comparisons do not isolate the contribution of any single component. Te variation across backbones indicates that the structured auditing pipeline does not translate uniformly across model families.

\paragraph{Decision Agreement.}
\autoref{tab:acc_vs_human} shows that FinAuditor achieves higher three-class agreement than the LLM-as-a-Judge baselines across most backbones and horizons. GPT-4.1 reaches the highest average agreement of 0.449, followed by Qwen3.5-122B with 0.444. The LLM-as-a-Judge results range from 0.114 to 0.248 and remain below the expected agreement of a uniform random predictor. As shown in \autoref{app:dataset_stats}, the benchmark reference is BUY-skewed, so support-leaning outputs can inflate agreement. We therefore treat this metric as a diagnostic rather than the primary evaluation signal. The contrast between agreement and ranking alignment shows that stronger instance-level matching does not necessarily preserve the relative ordering of systems.

\paragraph{Backbone-Dependent Tool Effects.}
\autoref{tab:ablation_main} shows no uniform effect from removing individual tools. Removing semantic search lowers the Qwen3.5-9B ranking estimate from 0.546 to 0.452, while removing web search lowers the DeepSeek-V3 estimate from 0.512 to 0.351. Removing the code interpreter slightly raises the DeepSeek-V3 estimate, and removing semantic search or web search raises the Qwen3.5-122B estimate above the full configuration. The agreement gains observed without the code interpreter coincide with a shift toward \texttt{Supported} verdicts rather than a consistent improvement in ranking alignment. Zero-Shot Direct Verdict yields negative estimates for Qwen3.5-9B and Qwen3.5-122B. These results are descriptive and indicate that auditing behavior depends more on the backbone and pipeline configuration than on model scale alone.

\subsection{Rubric-based Quality Assessment (RQ2)}
\label{sec:rq2_results}

\paragraph{Overall Improvement.}
\autoref{tab:rubrics_with_direct_baseline_full} compares rubric-based scoring with DirectScore across five dimensions and five backbones. Rubric decomposition improves the overall team-level Spearman correlation for every backbone. The largest gains occur on Qwen3.5-122B, increasing from $-0.182$ to $0.734$, and GPT-4.1, increasing from $-0.098$ to $0.769$. Pearson $r$ and Kendall $\tau$ show similar trends. These results associate checklist decomposition with stronger benchmark alignment, but they do not establish reduced judge bias or improved run-to-run stability. All correlations are point estimates computed from 12 teams.

\paragraph{Dimension-Level Analysis.}
The most consistent gains occur for Clarity, Persuasiveness, and Usefulness, whose checklist items are tied to observable report evidence. Logic shows smaller but generally positive gains. Readability is the main exception, with negative Spearman correlations across all five backbones. The sensitivity analysis in \autoref{tab:no_readability} shows that removing Readability preserves or improves the overall correlation for four of five backbones. Fin-o1-8B achieves the highest overall rubric correlation with $\rho=0.902$. We therefore treat the 26-item rubric as an engineering evaluation protocol rather than a validated professional assessment instrument.

\begin{table*}[!htbp]
\centering
\scriptsize
\setlength{\tabcolsep}{8pt}
\resizebox{\textwidth}{!}{%
\begin{tabular}{llcccc}
\toprule
\textbf{Category} & \textbf{Method (Backbone)} & \textbf{Spearman $\rho$ $\uparrow$} & \textbf{Pearson $r$ $\uparrow$} & \textbf{Kendall $\tau$ $\uparrow$} & \textbf{Rank-MSE $\downarrow$} \\
\midrule
\multirow{1}{*}{Statistical}
& Random            & 0.000 & 0.000 & 0.000 & 23.83 \\
\midrule
& {AutoEval (GPT-4.1, Earnings2Insights)} & $-$0.245 & $-$0.184 & $-$0.168 & 29.62 \\
\multirow{5}{*}{LLM-as-a-Judge}
& GPT-4.1             & $-$0.273 & $-$0.055 & $-$0.168 & 30.67 \\
& DeepSeek-V3       & $-$0.011 & $-$0.058 & $-$0.031 & 23.67 \\
& Fin-o1-8B         & 0.053 & 0.026 & $-$0.016 & 23.00 \\
& Qwen3.5-9B        & $-$0.333 & $-$0.211 & $-$0.185 & 31.50 \\
& Qwen3.5-122B      & $-$0.151 & $-$0.205 & $-$0.109 & 27.00 \\
\midrule
\multirow{7}{*}{Agentic Methods}
& FinGPT-Forecaster          & 0.452 & \underline{0.506} & 0.382 & 12.83 \\
& TradingAgents (Qwen3.5-9B) & $-$0.018 & 0.137 & 0.000 & 23.17 \\
\cmidrule(lr){2-6}
& FinAuditor$^\dagger$ (GPT-4.1)       & 0.333 & 0.456 & 0.198 & 16.17 \\
& FinAuditor$^\dagger$ (DeepSeek-V3)  & \underline{0.512} & \textbf{0.559} & \underline{0.400} & \textbf{10.67} \\
& FinAuditor$^\dagger$ (Qwen3.5-9B)   & \textbf{0.546} & 0.494 & \textbf{0.443} & \underline{11.00} \\
& FinAuditor$^\dagger$ (Qwen3.5-122B) & 0.135 & 0.065 & 0.109 & 19.50 \\
& FinAuditor$^\dagger$ (Fin-o1-8B)    & 0.507 & 0.435 & \underline{0.400} & 11.33 \\
\bottomrule
\end{tabular}%
}
\caption{Team-level ranking alignment with the original Earnings2Insights team ranking based on directional accuracy on Earnings2Insights ($n{=}12$ teams). For each method, we aggregate mapped decision agreement by team, rank the 12 teams, and compare this ordering with the benchmark-derived ranking. Higher $\rho$, $r$, $\tau$ and lower Rank-MSE indicate better alignment. $\dagger$ denotes our method. Best results in each column are in \textbf{bold}; second-best are \underline{underlined}. Random denotes the expected alignment of a random team ranking. Given $n{=}12$, all correlations carry substantial uncertainty; bootstrap CIs and permutation $p$-values are in \autoref{app:uncertainty} (Table~\ref{tab:uncertainty}).}
\label{tab:main_ranking}
\end{table*}

\begin{table*}[!htbp]
\centering
\scriptsize
\setlength{\tabcolsep}{14pt}
\resizebox{\textwidth}{!}{%
\begin{tabular}{llcccc}
\toprule
\textbf{Category} & \textbf{Method (Backbone)} & \textbf{Day} $\uparrow$ & \textbf{Week} $\uparrow$ & \textbf{Month} $\uparrow$ & \textbf{Avg.} $\uparrow$ \\
\midrule
\multirow{1}{*}{Statistical}
& Random            & 0.333 & 0.333 & 0.333 & 0.333 \\
\midrule
\multirow{5}{*}{LLM-as-a-Judge}
& GPT-4.1           & 0.323 & 0.225 & 0.196 & 0.248 \\
& DeepSeek-V3       & 0.184 & 0.156 & 0.119 & 0.153 \\
& Fin-o1-8B         & 0.203 & 0.185 & 0.156 & 0.181 \\
& Qwen3.5-9B        & 0.155 & 0.098 & 0.089 & 0.114 \\
& Qwen3.5-122B      & 0.162 & 0.130 & 0.110 & 0.134 \\
\midrule
\multirow{5}{*}{Agentic Methods}
& FinAuditor$^\dagger$ (GPT-4.1)      & \underline{0.428} & \underline{0.441} & \textbf{0.478} & \textbf{0.449} \\
& FinAuditor$^\dagger$ (DeepSeek-V3)  & 0.412 & \textbf{0.458} & \underline{0.457} & 0.442 \\
& FinAuditor$^\dagger$ (Qwen3.5-9B)   & 0.335 & 0.335 & 0.331 & 0.334 \\
& FinAuditor$^\dagger$ (Qwen3.5-122B) & \textbf{0.442} & 0.432 & \underline{0.457} & \underline{0.444} \\
& FinAuditor$^\dagger$ (Fin-o1-8B)    & 0.331 & 0.336 & 0.366 & 0.344 \\
\bottomrule
\end{tabular}%
}
\caption{Three-class decision agreement (BUY/HOLD/SELL) of system verdicts against benchmark annotator decisions across three time horizons. INCONCLUSIVE verdicts are mapped to HOLD; all three classes (including Neutral/HOLD) are included in both numerator and denominator, giving an expected agreement of 0.333 for a uniform three-class random predictor. LLM-as-a-Judge disables all external tools while retaining the structured verdict protocol. $\dagger$ denotes our full tool-augmented method. Best results in each column are in \textbf{bold}; second-best are \underline{underlined}. This diagnostic differs from the original Earnings2Insights directional-accuracy metric, which excludes Neutral decisions and evaluates directions against realized returns.}
\label{tab:acc_vs_human}
\end{table*}


\begin{table*}[!htbp]
\centering
\scriptsize
\resizebox{\textwidth}{!}{%
\begin{tabular}{ll c cccc}
\toprule
\multirow{2}{*}{\textbf{Backbone}} & \multirow{2}{*}{\textbf{Configuration}} & \textbf{Agreement} & \multicolumn{4}{c}{\textbf{Ranking Alignment}} \\
\cmidrule(lr){3-3} \cmidrule(lr){4-7}
& & \textbf{Avg. Acc} & \textbf{Spearman $\rho$ $\uparrow$} & \textbf{Pearson $r$ $\uparrow$} & \textbf{Kendall $\tau$ $\uparrow$} & \textbf{Rank-MSE $\downarrow$} \\
\midrule
\multirow{5}{*}{DeepSeek-V3}
& Full FinAuditor              & 0.442 & 0.512 & 0.559 & 0.400 & 10.67 \\
& \quad w/o Semantic Search    & 0.370 & 0.486 & 0.457 & 0.369 & 12.33 \\
& \quad w/o Code Interpreter   & 0.464 & 0.522 & 0.642 & 0.382 & 11.00 \\
& \quad w/o Web Search         & 0.452 & 0.351 & 0.501 & 0.246 & 15.67 \\
& \quad Zero-Shot Direct Verdict & 0.284 & 0.340 & 0.332 & 0.185 & 15.33 \\
\midrule
\multirow{5}{*}{Qwen3.5-9B}
& Full FinAuditor              & 0.334 & 0.546 & 0.494 & 0.443 & 11.00 \\
& \quad w/o Semantic Search    & 0.204 & 0.452 & 0.332 & 0.357 & 13.00 \\
& \quad w/o Code Interpreter   & 0.483 & 0.380 & 0.505 & 0.264 & 14.50 \\
& \quad w/o Web Search         & 0.377 & 0.518 & 0.490 & 0.412 & 11.33 \\
& \quad Zero-Shot Direct Verdict & 0.110 & $-$0.186 & $-$0.161 & $-$0.107 & 28.33 \\
\midrule
\multirow{5}{*}{Qwen3.5-122B}
& Full FinAuditor              & 0.443 & 0.135 & 0.065 & 0.109 & 19.50 \\
& \quad w/o Semantic Search    & 0.220 & 0.340 & 0.285 & 0.260 & 16.33 \\
& \quad w/o Code Interpreter   & 0.478 & 0.270 & 0.456 & 0.168 & 17.67 \\
& \quad w/o Web Search         & 0.485 & 0.333 & 0.482 & 0.198 & 16.17 \\
& \quad Zero-Shot Direct Verdict & 0.241 & $-$0.127 & $-$0.054 & $-$0.016 & 27.00 \\
\bottomrule
\end{tabular}
}
\caption{Ablation study on average decision agreement and team-level ranking alignment. \textbf{Avg. Acc} is the unweighted mean of team-level three-class agreement (BUY/HOLD/SELL) across the 12 teams;
it can differ slightly from the horizon-averaged value in Table~\ref{tab:acc_vs_human} because the two tables use different aggregation orders and rounding. For ranking alignment, higher $\rho$, $r$, $\tau$, and lower Rank-MSE indicate better preservation of the original Earnings2Insights team ranking. The LLM-as-a-Judge baseline disables tools but retains the structured verdict protocol, whereas
Zero-Shot Direct Verdict removes both tool access and iterative verification. These are descriptive pipeline comparisons and do not isolate causal tool effects.}
\label{tab:ablation_main}
\end{table*}


\begin{table*}[!htbp]
\centering
\scriptsize
\setlength{\tabcolsep}{2pt}
\resizebox{\textwidth}{!}{%
\begin{tabular}{ll ccc ccc ccc ccc ccc}
\toprule
\textbf{Dimension} & \textbf{Method}
& \multicolumn{3}{c}{\textbf{DeepSeek-V3}}
& \multicolumn{3}{c}{\textbf{GPT-4.1}}
& \multicolumn{3}{c}{\textbf{Qwen3.5-9B}}
& \multicolumn{3}{c}{\textbf{Qwen3.5-122B}}
& \multicolumn{3}{c}{\textbf{Fin-o1-8B}} \\
\cmidrule(lr){3-5}
\cmidrule(lr){6-8}
\cmidrule(lr){9-11}
\cmidrule(lr){12-14}
\cmidrule(lr){15-17}
&
& $r$ & $\rho$ & $\tau$
& $r$ & $\rho$ & $\tau$
& $r$ & $\rho$ & $\tau$
& $r$ & $\rho$ & $\tau$
& $r$ & $\rho$ & $\tau$ \\
\midrule
\multirow{2}{*}{Clarity}
& DirectScore
& 0.107 & 0.190 & 0.186
& $-$0.047 & $-$0.207 & $-$0.046
& $-$0.137 & $-$0.119 & $-$0.061
& $-$0.221 & $-$0.203 & $-$0.030
& 0.479 & 0.413 & 0.333 \\
& Rubrics$^\dagger$
& 0.903 & 0.811 & 0.636
& 0.822 & 0.860 & 0.727
& 0.645 & 0.483 & 0.394
& 0.853 & \textbf{0.909} & 0.758
& 0.867 & 0.825 & 0.667 \\
\midrule
\multirow{2}{*}{Logic}
& DirectScore
& 0.603 & 0.434 & 0.333
 & 0.185 & 0.109 & 0.107
& $-$0.151 & $-$0.070 & $-$0.030
& $-$0.350 & $-$0.189 & $-$0.121
& 0.634 & 0.448 & 0.333 \\
& Rubrics$^\dagger$
& 0.608 & 0.455 & 0.364
 & 0.492 & 0.294 & 0.242
& 0.321 & 0.098 & 0.061
& 0.295 & 0.126 & 0.091
& 0.746 & \textbf{0.678} & 0.515 \\
\midrule
\multirow{2}{*}{Persuasiveness}
& DirectScore
& 0.696 & 0.613 & 0.412
& 0.211 & 0.000 & 0.121
& 0.124 & 0.175 & 0.121
& $-$0.141 & $-$0.105 & $-$0.152
& 0.684 & 0.573 & 0.424 \\
& Rubrics$^\dagger$
& 0.860 & \textbf{0.867} & 0.697
& 0.771 & \textbf{0.867} & 0.727
& 0.672 & 0.650 & 0.485
& 0.791 & 0.776 & 0.606
& 0.814 & 0.846 & 0.667 \\
\midrule
\multirow{2}{*}{Readability}
& DirectScore
& 0.200 & 0.182 & 0.152
& $-$0.171 & $-$0.144 & $-$0.076
& $-$0.032 & $-$0.105 & $-$0.121
& 0.019 & $-$0.004 & 0.046
& 0.646 & \textbf{0.585} & 0.412 \\
& Rubrics$^\dagger$
& $-$0.292 & $-$0.601 & $-$0.394
& $-$0.172 & $-$0.049 & $-$0.030
& $-$0.184 & $-$0.587 & $-$0.455
& $-$0.166 & $-$0.406 & $-$0.333
& 0.068 & $-$0.007 & 0.061 \\
\midrule
\multirow{2}{*}{Usefulness}
& DirectScore
& 0.648 & 0.622 & 0.394
& 0.317 & 0.175 & 0.152
& $-$0.159 & $-$0.217 & $-$0.121
& $-$0.275 & $-$0.168 & $-$0.121
& 0.643 & 0.594 & 0.455 \\
& Rubrics$^\dagger$
& 0.810 & 0.774 & 0.595
& 0.819 & 0.839 & 0.667
& 0.686 & 0.650 & 0.515
& 0.778 & 0.902 & 0.727
& 0.933 & \textbf{0.937} & 0.788 \\
\midrule
\multirow{2}{*}{\textbf{Overall}}
& DirectScore
& 0.518 & 0.554 & 0.400
& $-$0.004 & $-$0.098 & 0.030
& $-$0.136 & $-$0.175 & $-$0.152
& $-$0.285 & $-$0.182 & $-$0.091
& 0.588 & 0.545 & 0.394 \\
& Rubrics$^\dagger$
& 0.833 & 0.874 & 0.697
& 0.687 & 0.769 & 0.606
& 0.464 & 0.322 & 0.212
& 0.685 & 0.734 & 0.545
& 0.839 & \textbf{0.902} & 0.788 \\
\bottomrule
\end{tabular}%
}
\caption{Team-level correlations between automatic quality scores and benchmark annotator ratings across five dimensions. DirectScore assigns 1--7 scores directly, while FinAuditor Rubrics aggregates 0--10 checklist-item scores into 1--7 dimension scores. Results are based on 12 teams and reported as point estimates; the best Spearman $\rho$ per dimension is in \textbf{bold}.}
\label{tab:rubrics_with_direct_baseline_full}
\end{table*}



\section{Discussion}
\label{sec:discussion}

\paragraph{Agreement is not auditing quality.}
Removing the code interpreter reduces the \texttt{Refuted} rate from 34.0\% to 14.2\% on Qwen3.5-9B and from 26.3\% to 17.7\% on DeepSeek-V3, while increasing the \texttt{Supported} rate. For Qwen3.5-9B, three-class agreement rises from 0.334 to 0.483, whereas team-level ranking alignment falls from 0.546 to 0.380. This contrast shows that higher agreement with a BUY-skewed reference does not necessarily indicate better auditing. We therefore treat agreement as a diagnostic and interpret these ablations descriptively rather than as causal evidence of tool quality. Statistical uncertainty over the 12 teams is reported in Appendix~\ref{app:uncertainty}.

\paragraph{Larger LLMs are not always better.}
Qwen3.5-122B achieves higher instance-level agreement than Qwen3.5-9B, yet substantially lower ranking alignment. One possible explanation is backbone-specific verdict calibration: the larger model may produce more \texttt{SUPPORTED} or \texttt{INCONCLUSIVE} decisions, compressing between-team score variation. The current experiments do not identify the causal mechanism; we treat this as a hypothesis and do not claim a general inverse-scaling law.

\paragraph{Different roles of annotator decisions and realized returns.}
Auditing asks whether a report's reasoning is evidence-grounded, not whether the recommendation is later vindicated by the market. Realized returns conflate reasoning quality with market luck, and single-name returns at short horizons are noisy. The Earnings2Insights human annotations capture decisions after reading each report; they are a benchmark reference, not a professional-audit gold standard. We therefore use annotator decisions as the reference for report-level agreement, while retaining the original benchmark ranking based on directional accuracy against realized returns for the separate team-level ranking analysis.

\begin{table}[htbp]
\centering
\scriptsize
\renewcommand{\arraystretch}{0.9}
\setlength{\tabcolsep}{3.5pt}
\resizebox{1.0\columnwidth}{!}{
\begin{tabular}{l|c c|c c c c}
\toprule
\textbf{Framework} & \textbf{Domain} & \textbf{Type} & \textbf{Tool} & \textbf{Evi.} & \textbf{Trace} & \textbf{Pro.} \\
\midrule
G-Eval~\citep{liu-etal-2023-g}                                      & General & Static & \xmark & \xmark & \xmark & \xmark \\
CheckEval~\citep{lee-etal-2025-checkeval}                           & General & Rubric & \xmark & \xmark & \xmark & \xmark \\
Findeis et al.~\citep{findeis-etal-2025-external}                   & General & Agentic & \cmark & $\circ$ & \xmark & $\circ$ \\
Earnings2Insights~\citep{takayanagi-etal-2025-earnings2insights}    & Finance & Static & \xmark & $\circ$ & \xmark & \xmark \\
Goldsack et al.~\citep{goldsack-etal-2025-facts}                    & Finance & Agentic & $\circ$ & $\circ$ & \xmark & $\circ$ \\
TradingAgents~\citep{xiao2025tradingagentsmultiagentsllmfinancial}  & Finance & Agentic & \cmark & \cmark & \xmark & \cmark \\
MarketSenseAI 2.0~\citep{Fatouros2025MarketSenseAI2E}               & Finance & Agentic & \cmark & $\circ$ & \xmark & $\circ$ \\
FinRpt~\citep{Jin_Li_Zhang_Yan_2026}                                & Finance & Agentic & \xmark & $\circ$ & \xmark & \xmark \\
FinDeepResearch~\citep{zhu2026findeepresearchevaluatingdeepresearch}& Finance & Rubric & $\circ$ & \cmark & $\circ$ & $\circ$ \\
\midrule \rowcolor{lightblue}   \textbf{FinAuditor (ours)}          & Finance & Agentic & \cmark & \cmark & \cmark & \cmark \\
\bottomrule
\end{tabular}
}
\caption{
Comparison with existing frameworks.
\textbf{Tool}: tool-augmented verification.
\textbf{Evi.}: evidence-grounded evaluation.
\textbf{Trace}: explicit evidence trails.
\textbf{Pro.}: proactive evidence retrieval.
$\circ$ denotes partial support.
Generation-oriented systems are included for positioning and are not controlled evaluation baselines.
}
\label{tab:related_work}
\end{table}

\section{Related Work}
\label{sec:related_work}

\paragraph{Financial Auditing and Report Evaluation.}
\label{sec:rw_tasks}

Existing financial auditing spans document-level auditing~\citep{wang2026finauditingfinancialtaxonomystructuredmultidocument} and question-level financial reasoning benchmarks~\citep{chen-etal-2021-finqa, chen-etal-2022-convfinqa, reddy-etal-2024-docfinqa, choi2025finagentbenchbenchmarkdatasetagentic, klimaszewski-etal-2025-avenibench}, which focus on structured consistency or numerical reasoning rather than auditing generated analytical reports.
The setting closest to ours is report-level decision auditing: Earnings2Insights~\citep{takayanagi-etal-2025-earnings2insights} evaluates reports through downstream human decisions but does not verify report claims, while FinDeepResearch~\citep{zhu2026findeepresearchevaluatingdeepresearch} audits analyst-style outputs without evaluating recommendation credibility.
FinAuditor differs from both by combining earnings-call retrieval, sandboxed numerical verification, and structured horizon-specific credibility verdicts.


\paragraph{Evaluation Paradigms: Static, Rubric, Agentic.}
\label{sec:rw_models}

Three paradigms dominate text evaluation in finance.
\emph{Static LLM-as-a-Judge} methods rely on single-pass scoring but suffer from prompt sensitivity and verbosity bias~\citep{liu-etal-2023-g,NEURIPS2023_91f18a12,dubois2025lengthcontrolledalpacaevalsimpleway,wang2023largelanguagemodelsfair,lee-etal-2025-checkeval}.
\emph{Rubric-based} evaluation improves scoring consistency through atomic criteria but remains non-interactive~\citep{lee-etal-2025-checkeval,zhu2026findeepresearchevaluatingdeepresearch}. CheckEval, for example, uses binary item-level judgments, whereas FinAuditor assigns graded scores to each item and requires supporting evidence.
\emph{Agentic} frameworks couple reasoning with tool use~\citep{yao2023react,DBLP:conf/www/MaHLF25,putta-etal-2025-claimcheck}, but primarily target report generation rather than auditing~\citep{xiao2025tradingagentsmultiagentsllmfinancial,Fatouros2025MarketSenseAI2E,Jin_Li_Zhang_Yan_2026,li-etal-2024-alphafin,goldsack-etal-2025-facts}.
Domain-specialized financial models can serve as static solvers~\citep{yang2025fingptopensourcefinanciallarge,liu2026finr1largelanguagemodel,qian2025fino1transferabilityreasoningenhancedllms}.
FinAuditor integrates transcript retrieval, sandboxed numerical verification, and web search into a single ReAct loop for report-level auditing.

\paragraph{Tool-Augmented LLM Evaluators.}
The closest general-domain work is \citet{findeis-etal-2025-external}, who augment LLM annotators with web search and code execution, finding that external tools improve annotation quality in many but not all settings. FinAuditor applies this principle to financial reports. It checks investment recommendations at three forecast horizons using earnings-call retrieval, pre-call market data, and structured credibility verdicts rather than general factual or code tasks.Report quality is assessed separately through a 26-item graded rubric. Our results also show that agreement with a BUY-skewed reference can increase without improving the relative ranking of the systems.

\paragraph{Datasets and Positioning.}
\label{sec:rw_datasets}
As summarized in \autoref{tab:dataset_compare}, among the datasets compared, only Earnings2Insights satisfies all five requirements of decision-grounded report auditing; \autoref{tab:related_work} contrasts FinAuditor with the closest prior work.

\section{Conclusion}

We presented FinAuditor, an agentic auditor that reformulates financial report assessment from passive text scoring into proactive process verification. Through a ReAct loop over three tool interfaces, FinAuditor produces per-horizon credibility verdicts with structured evidence trails and rubric-based quality scores. On the best-performing backbones it achieves moderate alignment with benchmark-derived team rankings, whereas tool-disabled LLM-as-a-Judge configurations generally yield lower ranking-alignment point estimates; backbone-dependent effects and statistical uncertainty limit stronger claims. These aggregate alignment results should not be interpreted as validation of individual credibility verdicts. For report quality, the rubric yields higher overall team-level correlation with annotator ratings than DirectScore on all five backbones.
We hope FinAuditor offers a starting point for evaluation systems in which evidence trails, rather than scalar ratings, become the primary unit of accountability.

\section*{Limitations}

The empirical findings are specific to the Earnings2Insights benchmark, which contains English reports on US-listed companies from 12 participating systems. The team-level estimates reported here should therefore be interpreted within this benchmark setting and with appropriate attention to statistical uncertainty. The benchmark provides human annotator decisions and realized-return references, but does not provide expert-adjudicated labels for individual claims or credibility verdicts. Inter-annotator agreement and agreement with financial experts remain unverified in this study. We therefore do not claim individual-verdict correctness or professional financial-audit validity. Broader validation will require evaluation on additional financial datasets and across additional markets, languages, reporting standards, and expert-annotated settings.

Several methodological questions remain open. Claim selection, evidence-sufficiency assessment, stopping, and verdict generation are mediated by the underlying LLM, while the current rubric assigns equal weight to all dimensions. Further evaluation is needed to assess these intermediate decisions and examine expert-informed or data-driven weighting schemes. Reports can be processed independently, but efficiency in large scale remains to be measured. Adapting the parser, evidence sources, and rubric to earnings summaries, analyst reports, or financial question answering would allow us to test transfer across tasks. A comparison with a verifier given the same evidence in a  single pass would help separate the effects of evidence access from those of interaction structure.

\section*{Ethical Considerations}

FinAuditor is positioned as an evaluation tool that audits AI-generated investment reports rather than as a system that generates investment advice. The verdicts and quality scores produced by FinAuditor are intended to support human reviewers in assessing report credibility, and should not be interpreted as standalone investment recommendations. The investment reports, earnings-call transcripts, and human annotations come from the publicly released Earnings2Insights benchmark. We additionally use publicly accessible historical stock-price data and public web sources for supplementary evidence. Moreover, no private financial data or live trading infrastructure is used. The original web-search traces were not stored as frozen snapshots, which we acknowledge as a reproducibility limitation.

\paragraph{Use of AI assistants.}
We used AI assistants to refine the English prose, format LaTeX tables, and assist in drafting the manuscript. All AI-assisted content was thoroughly reviewed, verified, and edited by the human authors, who take full responsibility for the final paper.

\section*{Acknowledgements}
This work was partially funded by the European Union under the AIRIS project (Grant Agreement No. 101289094). Views and opinions expressed are, however, those of the author(s) only and do not necessarily reflect those of the European Union or the European Health and Digital Executive Agency (HaDEA). Neither the European Union nor the granting authority can be held responsible for them.
The authors acknowledge The Fin AI community
for its research support, feedback, and collaborative environment that contributed to this work.

\bibliography{anthology,custom}

\appendix

\renewcommand{\floatpagefraction}{0.85}
\renewcommand{\dblfloatpagefraction}{0.85}

\section{Dataset Statistics}
\label{app:dataset_stats}

We report the BUY-bias distribution that motivates our metric choices in \S\ref{sec:discussion}. The Earnings2Insights benchmark exhibits a strong BUY skew on both the report side and the annotator-decision side. Annotator decisions favor BUY in 58.1\%, 64.1\%, and 65.2\% of cases for Day, Week, and Month horizons respectively. AI-generated reports show an even more pronounced asymmetry, with SELL recommendations constituting only 6 to 10\% of report outputs compared to 26 to 28\% of annotator decisions. \autoref{tab:bias} summarizes the distribution. This asymmetry motivates our use of team-level ranking alignment as the primary metric and underlies the analysis in \S\ref{sec:discussion}.

\begin{table}[!htbp]
\centering
\footnotesize
\setlength{\tabcolsep}{6pt}
\begin{tabular*}{\columnwidth}{@{\extracolsep{\fill}}lccc@{}}
\toprule
\textbf{Source (Horizon)} & \textbf{BUY} & \textbf{SELL} & \textbf{HOLD} \\
\midrule
Report (Day)   & 47 & 6  & 47 \\
Report (Week)  & 65 & 8  & 27 \\
Report (Month) & 63 & 10 & 28 \\
\midrule
annotator (Day)    & 58 & 28 & 14 \\
annotator (Week)   & 64 & 27 & 9  \\
annotator (Month)  & 65 & 26 & 9  \\
\bottomrule
\end{tabular*}
\caption{Decision distribution (\%) in Earnings2Insights across three horizons. AI-generated reports recommend SELL 3 to 4 times less frequently than crowdworker annotators.}
\label{tab:bias}
\end{table}

\begin{table*}[!tp]
\centering
\setlength{\tabcolsep}{6pt}
\scriptsize
\resizebox{\textwidth}{!}{%
\begin{tabular}{l l c c c c c}
\toprule
\textbf{Dataset} & \textbf{Primary Task} &
\textbf{R1 Report} & \textbf{R2 Decision} &
\textbf{R3 Multi-Horizon} & \textbf{R4 Transcript} &
\textbf{R5 Stock GT} \\
\midrule
FinQA \citep{chen-etal-2021-finqa}       & Numerical QA            & \xmark & \xmark & \xmark   & \xmark   & \xmark \\
ConvFinQA \citep{chen-etal-2022-convfinqa}       & Numerical QA            & \xmark & \xmark & \xmark   & \xmark   & \xmark \\
DocFinQA  \citep{reddy-etal-2024-docfinqa}                         & Long-Context QA         & \xmark & \xmark & \xmark   & \xmark   & \xmark \\
FinanceBench  \citep{islam2023financebenchnewbenchmarkfinancial}    & Financial QA          & \xmark & \xmark & \xmark   & \xmark   & \xmark \\
ECTSum \citep{mukherjee-etal-2022-ectsum}                 & Transcript Summary      & \xmark & \xmark & \xmark   & \cmark   & \xmark \\
FinBen \citep{NEURIPS2024_adb1d9fa}                       & Multi-Task Benchmark    & \xmark & $\circ$ & \xmark  & $\circ$  & \xmark \\
MultiFinBen \citep{peng2025multifinbenbenchmarkinglargelanguage} & Multi-Task Benchmark    & \xmark & $\circ$ & \xmark  & $\circ$  & $\circ$ \\
FinAuditing \citep{wang2026finauditingfinancialtaxonomystructuredmultidocument}
                                                          & XBRL Doc.\ Conflict     & \xmark & \xmark & \xmark   & \xmark   & \xmark \\
InvestorBench \citep{li-etal-2025-investorbench}          & Agent Decision-Making   & \xmark & \cmark & $\circ$  & \xmark   & \cmark \\
FinDeepResearch \citep{zhu2026findeepresearchevaluatingdeepresearch}
                                                          & DR Report Audit         & \cmark & \xmark & \xmark   & \xmark   & \xmark \\
\textbf{Earnings2Insights} \citep{takayanagi-etal-2025-earnings2insights}
                                                          & \textbf{Report Generation}   & \cmark & \cmark & \cmark   & \cmark   & \cmark \\
\bottomrule
\end{tabular}%
}
\caption{Suitability of candidate financial datasets for decision-grounded report auditing.
\textbf{R1}~AI-generated investment reports;
\textbf{R2}~annotator investment decisions (benchmark reference);
\textbf{R3}~multiple time horizons;
\textbf{R4}~earnings-call transcripts;
\textbf{R5}~realized stock-price labels.
\cmark{}~=~supported; \xmark{}~=~not supported; $\circ$~=~partially supported.}
\label{tab:dataset_compare}
\end{table*}


\section{Verdict Distribution under Ablation}
\label{app:verdict_dist}

To substantiate the interpretation in \S\ref{sec:discussion} that the apparent accuracy gain under w/o Code Interpreter coincides with suppressed refutation rather than improved judgment, we report the verdict distribution across ablation configurations. \autoref{tab:verdict_dist} shows that removing the code interpreter reduces the \texttt{Refuted} rate for DeepSeek-V3 (26.3\% to 17.7\%) and Qwen3.5-9B (34.0\% to 14.2\%). For Qwen3.5-122B, the rate changes only slightly, from 12.6\% to 13.0\%. The \texttt{Supported} rate increases for all three backbones. Given the BUY-skewed benchmark reference, this pattern is consistent with the possibility that higher agreement can result from fewer refutations rather than improved verification quality. Since the Earnings2Insights reference is BUY-leaning (\autoref{app:dataset_stats}), a shift toward \texttt{Supported} verdicts is consistent with, but does not by itself prove, the interpretation that inflated agreement results from suppressed refutation rather than improved verification quality.

\begin{table}[!htbp]
\centering
\footnotesize
\setlength{\tabcolsep}{4pt}
\resizebox{\linewidth}{!}{%
\begin{tabular}{llccc}
\toprule
\textbf{Backbone} & \textbf{Configuration} & \textbf{Sup.} & \textbf{Ref.} & \textbf{Inc.} \\
\midrule
\multirow{4}{*}{DeepSeek-V3}
& Full FinAuditor                                 & 69.1 & 26.3 & 4.6 \\
& \quad w/o Semantic Search                       & 61.5 & 27.3 & 11.2 \\
& \quad \cellcolor{ablup}w/o Code Interpreter     & \cellcolor{ablup}76.5 & \cellcolor{ablup}17.7 & \cellcolor{ablup}5.8 \\
& \quad w/o Web Search                            & 69.4 & 27.5 & 3.2 \\
\midrule
\multirow{4}{*}{Qwen3.5-9B}
& Full FinAuditor                                 & 32.1 & 34.0 & 33.9 \\
& \quad w/o Semantic Search                       & 13.6 & 31.4 & 55.1 \\
& \quad \cellcolor{ablup}w/o Code Interpreter     & \cellcolor{ablup}73.2 & \cellcolor{ablup}14.2 & \cellcolor{ablup}12.5 \\
& \quad w/o Web Search                            & 37.2 & 33.3 & 29.5 \\
\midrule
\multirow{4}{*}{Qwen3.5-122B}
& Full FinAuditor                                 & 48.2 & 12.6 & 39.2 \\
& \quad w/o Semantic Search                       & 20.0 & 16.2 & 63.7 \\
& \quad \cellcolor{ablup}w/o Code Interpreter     & \cellcolor{ablup}69.3 & \cellcolor{ablup}13.0 & \cellcolor{ablup}17.7 \\
& \quad w/o Web Search                            & 66.0 & 13.7 & 20.3 \\
\bottomrule
\end{tabular}%
}
\caption{Verdict distribution (\%) across ablation configurations. Sup./Ref./Inc.\ denote \texttt{Supported}, \texttt{Refuted}, and \texttt{Inconclusive}. The \texttt{Refuted} rate drops sharply when the code interpreter is removed (highlighted), while the \texttt{Supported} rate rises correspondingly.}
\label{tab:verdict_dist}
\end{table}


\section{Ablation Ranking Alignment}
\label{app:ablation_ranking}

\autoref{tab:ablation_ranking} complements the per-team accuracy results of \autoref{tab:ablation_by_team} with the team-level ranking alignment of each ablation configuration. Higher $\rho$, $r$, $\tau$ and lower Rank-MSE indicate better alignment with benchmark-derived team ranking.

\begin{table*}[!tp]
\centering
\footnotesize
\resizebox{\textwidth}{!}{%
\begin{tabular}{llcccc}
\toprule
\textbf{Backbone} & \textbf{Configuration} & \textbf{Spearman $\rho$ $\uparrow$} & \textbf{Pearson $r$ $\uparrow$} & \textbf{Kendall $\tau$ $\uparrow$} & \textbf{Rank-MSE $\downarrow$} \\
\midrule
\multirow{5}{*}{DeepSeek-V3}
& Full FinAuditor              & 0.512 & 0.559 & 0.400 & 10.67 \\
& \quad w/o Semantic Search    & 0.486 & 0.457 & 0.369 & 12.33 \\
& \quad w/o Code Interpreter   & 0.522 & 0.642 & 0.382 & 11.00 \\
& \quad w/o Web Search         & 0.351 & 0.501 & 0.246 & 15.67 \\
& \quad Zero-Shot              & 0.340 & 0.332 & 0.185 & 15.33 \\
\midrule
\multirow{5}{*}{Qwen3.5-9B}
& Full FinAuditor              & 0.546 & 0.494 & 0.443 & 11.00 \\
& \quad w/o Semantic Search    & 0.452 & 0.332 & 0.357 & 13.00 \\
& \quad w/o Code Interpreter   & 0.380 & 0.505 & 0.264 & 14.50 \\
& \quad w/o Web Search         & 0.518 & 0.490 & 0.412 & 11.33 \\
& \quad Zero-Shot              & $-$0.186 & $-$0.161 & $-$0.107 & 28.33 \\
\midrule
\multirow{5}{*}{Qwen3.5-122B}
& Full FinAuditor              & 0.135 & 0.065 & 0.109 & 19.50 \\
& \quad w/o Semantic Search    & 0.340 & 0.285 & 0.260 & 16.33 \\
& \quad w/o Code Interpreter   & 0.270 & 0.456 & 0.168 & 17.67 \\
& \quad w/o Web Search         & 0.333 & 0.482 & 0.198 & 16.17 \\
& \quad Zero-Shot              & $-$0.127 & $-$0.054 & $-$0.016 & 27.00 \\
\bottomrule
\end{tabular}%
}
\caption{Ablation study on team-level ranking alignment. Higher $\rho$, $r$, $\tau$ and lower Rank-MSE indicate better alignment with benchmark-derived team ranking. Unlike agreement accuracy, ranking alignment evaluates whether a method preserves the relative ordering of the 12 teams and is less sensitive to inflated agreement caused by support or BUY bias.}
\label{tab:ablation_ranking}
\end{table*}


\section{Verdict Distribution: Full System}
\label{app:trace_diagnostics}

\autoref{tab:verdict_dist_full} reports the verdict distribution for the Full FinAuditor configuration across the four backbones for which saved parseable outputs were available. GPT-4.1 is omitted because the corresponding trace-level XML outputs were not available for this diagnostic analysis. All values are computed over the available (report, horizon) pairs; coverage varies for Qwen3.5-122B because a subset of outputs lacked parseable XML verdicts.

\begin{table}[!htbp]
\centering
\footnotesize
\setlength{\tabcolsep}{5pt}
\begin{tabular*}{\columnwidth}{@{\extracolsep{\fill}}lrrrr@{}}
\toprule
\textbf{Backbone} & \textbf{Pairs} & \textbf{Sup.} & \textbf{Ref.} & \textbf{Inc.} \\
\midrule
DeepSeek-V3   & 2265 & 69.1\% & 26.3\% & 4.6\% \\
Qwen3.5-9B    & 2265 & 32.1\% & 34.0\% & 33.9\% \\
Qwen3.5-122B  & 2223 & 48.2\% & 12.6\% & 39.2\% \\
Fin-o1-8B     & 2265 & 42.4\% & 35.0\% & 22.6\% \\
\bottomrule
\end{tabular*}
\caption{Verdict distribution (SUPPORTED / REFUTED / INCONCLUSIVE) for Full FinAuditor across available (report, horizon) pairs. GPT-4.1 trace-level outputs were not available for this diagnostic. Qwen3.5-122B processed 2223 of 2265 expected pairs (98.1\% coverage); remaining pairs lacked parseable output. The high INCONCLUSIVE rate for Qwen3.5-9B and Qwen3.5-122B indicates that these backbones more frequently withheld a definitive verdict, which maps to HOLD and compresses between-team score variation.}
\label{tab:verdict_dist_full}
\end{table}


\section{Rubric-based Quality Assessment: Full Checklist}
\label{sec:rubrics}

This appendix details the 26-item checklist used by the Rubric-based Quality Assessment module. The checklist combines general text-evaluation dimensions~\citep{lee-etal-2025-checkeval} with finance-oriented criteria inspired by selected CFA Institute and FINRA guidance, as described in \S\ref{sec:rubrics_methodology}. It is an engineering evaluation protocol and has not been validated as a professional compliance or financial-audit instrument.

\subsection{Scoring Mechanism}

Each item in dimension $d$ is rated by an LLM on a 0--10 satisfaction scale, where $0$ indicates that the criterion is not met at all and $10$ that it is fully met. The per-dimension score is the mean of its item scores, linearly mapped to the 1--7 scale to align with the Earnings2Insights human annotations~\citep{takayanagi-etal-2025-earnings2insights}. We adopt this graded scheme as an extension of the binary formulation in \citet{lee-etal-2025-checkeval} to retain more information than binary satisfaction labels:
\begin{align}
\bar{r}_d &= \frac{1}{N_d}\sum_{i=1}^{N_d} r_i^{(d)}, \qquad r_i^{(d)} \in \{0, 1, \ldots, 10\},
\label{eq:rubric_mean} \\
s_d &= 1 + \tfrac{6}{10}\,\bar{r}_d \in [1, 7],
\label{eq:rubric_score} \\
s_{\text{overall}} &= \tfrac{1}{5}\sum_{d=1}^{5} s_d.
\label{eq:rubric_overall}
\end{align}

\paragraph{Evaluation procedure.} For each checklist item the evaluating LLM must (i)~quote direct evidence from the report within a 30-word budget; (ii)~assign a satisfaction score $r_i^{(d)} \in \{0,1,\ldots,10\}$ based solely on that evidence; and (iii)~state a one-sentence rationale. If no relevant evidence is found, the default score is $0$.

\begin{table}[!htbp]
\centering
\footnotesize
\setlength{\tabcolsep}{3pt}
\begin{tabularx}{\columnwidth}{@{}l c X@{}}
\toprule
\textbf{Dimension} & \textbf{$N_d$} & \textbf{Source} \\
\midrule
Clarity        & 6 & \citet{fabbri-etal-2021-summeval} \\
Logic          & 5 & Finance-oriented criteria inspired by CFA/FINRA guidance \\
Persuasiveness & 5 & \citet{takayanagi-etal-2025-earnings2insights} \\
Readability    & 5 & \citet{fabbri-etal-2021-summeval} \\
Usefulness     & 5 & \citet{huang-etal-2025-decision} \\
\midrule
\textbf{Overall} & \textbf{26} & --- \\
\bottomrule
\end{tabularx}
\caption{Summary of the five evaluation dimensions.}
\label{tab:rubric_summary}
\end{table}

\subsection{Full Checklist}

To prevent an oversized float, the checklist is split by dimension across
Tables~\ref{tab:rubric_full}--\ref{tab:rubric_usefulness}.

\begin{table*}[!tp]
\centering
\footnotesize
\setlength{\tabcolsep}{4pt}
\renewcommand{\arraystretch}{1.08}
\begin{tabularx}{\textwidth}{@{}l X X@{}}
\toprule
\textbf{ID} & \textbf{Question} & \textbf{Judgment note} \\
\midrule
C1 & Does the report contain an explicit directional recommendation? & Vague expressions such as ``worth watching'' receive a low score. \\
C2 & Does the investment conclusion appear in a prominent position? & If no explicit conclusion, both C2 and C1 default to 0. \\
C3 & Does the report mention at least two specific financial metrics with analytical explanation? & High: ``Revenue \$5.2B, up 12\% YoY''. Low: ``Revenue \$5.2B''. \\
C4 & Does the report use content division (paragraphs, headings, bullets)? & A bare line break is not meaningful content division. \\
C5 & Does each content block address a single coherent topic? & Short reports may still receive a high score if logically clear. \\
C6 & If tables are present, do they include clear headers and labels? Defaults to 0 if no tables. & The 0-default treats tabular presentation as a positive quality signal. \\
\bottomrule
\end{tabularx}
\caption{Full checklist, Part 1 of 5: Clarity. Each item is rated $r_i^{(d)} \in \{0,\ldots,10\}$.}
\label{tab:rubric_full}
\end{table*}

\begin{table*}[!tp]
\centering
\footnotesize
\setlength{\tabcolsep}{4pt}
\renewcommand{\arraystretch}{1.08}
\begin{tabularx}{\textwidth}{@{}l X X@{}}
\toprule
\textbf{ID} & \textbf{Question} & \textbf{Judgment note} \\
\midrule
L1 & Is the conclusion supported by at least one concrete financial figure or event? & High: ``Revenue beat by 15\%, therefore Buy''. Low: ``Strong, therefore Buy''. \\
L2 & Does the report cover both positive and negative information? & Balanced coverage is a fair-and-balanced communication principle; this checklist is not a legal compliance test. \\
L3 & Are numerical relationships internally consistent? Defaults to high if no contradiction. & Asks whether a detected contradiction is explained. \\
L4 & Does the report reference forward-looking guidance? & Forward-looking content is the primary output of earnings calls. \\
L5 & Is the conclusion direction consistent with the data presented? & Reasoned explanations of inconsistency still receive a high score. \\
\bottomrule
\end{tabularx}
\caption{Full checklist, Part 2 of 5: Logic.}
\label{tab:rubric_logic}
\end{table*}

\begin{table*}[!tp]
\centering
\footnotesize
\setlength{\tabcolsep}{4pt}
\renewcommand{\arraystretch}{1.08}
\begin{tabularx}{\textwidth}{@{}l X X@{}}
\toprule
\textbf{ID} & \textbf{Question} & \textbf{Judgment note} \\
\midrule
P1 & Are claims supported by specific numbers rather than vague qualitative expressions? & High: ``Revenue rose 12\% YoY''. Low: ``Revenue grew well''. \\
P2 & Is the time horizon for the recommendation explicitly stated? & E2I evaluates at three horizons; a time window is necessary. \\
P3 & Does the report identify material risk factors and explain how they affect the recommendation? & Risk discussion is motivated by fair-and-balanced communication principles; this checklist is not a legal compliance test. \\
P4 & Do forward-looking judgments state their underlying assumptions? & Explicit assumptions improve transparency of forward-looking analysis and are inspired by communication and reasonable-basis principles. \\
P5 & Is the overall tone professionally objective rather than emotionally charged? & Emotional phrasing with supporting data may still score high. \\
\bottomrule
\end{tabularx}
\caption{Full checklist, Part 3 of 5: Persuasiveness.}
\label{tab:rubric_persuasiveness}
\end{table*}

\begin{table*}[!tp]
\centering
\footnotesize
\setlength{\tabcolsep}{4pt}
\renewcommand{\arraystretch}{1.08}
\begin{tabularx}{\textwidth}{@{}l X X@{}}
\toprule
\textbf{ID} & \textbf{Question} & \textbf{Judgment note} \\
\midrule
R1 & Does the report avoid extreme run-on sentences ($>$60 words, $>$3 nesting levels)? & Judge whether sentences require multiple re-readings. \\
R2 & Is the overall length reasonable? & $<$100 words or $>$3000 words without structure scores low. \\
R3 & Does the report avoid redundancy (same point repeated $>$2 times)? & Deliberate restatement for emphasis is not redundancy. \\
R4 & Can financial terminology be understood from context? & YoY and QoQ need no definition; EBITDA and FCF do. \\
R5 & Can the main argumentative logic be followed in a single linear read? & Holistic judgment integrating R1--R4. \\
\bottomrule
\end{tabularx}
\caption{Full checklist, Part 4 of 5: Readability.}
\label{tab:rubric_readability}
\end{table*}

\begin{table*}[!tp]
\centering
\footnotesize
\setlength{\tabcolsep}{4pt}
\renewcommand{\arraystretch}{1.08}
\begin{tabularx}{\textwidth}{@{}l X X@{}}
\toprule
\textbf{ID} & \textbf{Question} & \textbf{Judgment note} \\
\midrule
U1 & Can the reader determine the recommended direction without ambiguity? & Minimal usefulness baseline. \\
U2 & Does the report cover actual revenue and profit against expectations? & Transmitting earnings results is the primary value of an ECC report. \\
U3 & Does the report analyze future business direction? & Forward-looking analysis may improve decision usefulness when relevant. \\
U4 & Does the report identify at least one specific risk to investment value? & High: ``Rising rates increase debt-servicing cost''. Low: ``Market risks''. \\
U5 & Is content specific to this company and quarter, not boilerplate? & Score lower when a large portion of the text would apply unchanged to any earnings report. \\
\bottomrule
\end{tabularx}
\caption{Full checklist, Part 5 of 5: Usefulness. Dimension scores are computed via \autoref{eq:rubric_mean}--\autoref{eq:rubric_score}.}
\label{tab:rubric_usefulness}
\end{table*}

\section{Historical-Price Verification Metrics}
\label{app:formulas}

The code interpreter receives a pre-loaded DataFrame of pre-call OHLCV data (Date, Open, High, Low, Close, Volume). All dates are strictly before the earnings call. The following metrics can be computed from this input. They verify explicit historical numerical claims and provide descriptive pre-call context; they do not by themselves validate the direction of a post-call recommendation.

\paragraph{Simple return.}
\begin{equation}
r_t = \frac{P_t}{P_{t-1}}-1.
\end{equation}

\paragraph{Window return.}
\begin{equation}
R_{a:b} = \frac{P_b}{P_a}-1.
\end{equation}

\paragraph{Moving average.}
\begin{equation}
\operatorname{MA}_w(t)=\frac{1}{w}\sum_{j=0}^{w-1}P_{t-j}.
\end{equation}

\paragraph{Historical volatility.}
\begin{equation}
\sigma_w(t)=
\sqrt{\frac{1}{w-1}
\sum_{j=0}^{w-1}(r_{t-j}-\bar r_w)^2}.
\end{equation}

\paragraph{Drawdown.}
\begin{equation}
\operatorname{DD}_t=
\frac{P_t-\max_{s\leq t}P_s}
{\max_{s\leq t}P_s}.
\end{equation}

\paragraph{Volume change.}
\begin{equation}
\Delta V_{a:b}=
\frac{\bar V_b-\bar V_a}{\bar V_a}.
\end{equation}

\begin{algorithm}[!b]
\footnotesize
\caption{FinAuditor verification loop for horizon $\tau$.}
\label{alg:react}
\begin{algorithmic}[1]
\Require Rationale $\rho_\tau$; tool set $\mathcal{A} = \{\text{SemSearch}, \text{CodeInterp}, \text{WebSearch}\}$; budget $K$
\State $E_\tau \gets \emptyset$
\For{$k = 1, \ldots, K$}
    \State $\text{plan}_k \gets \textsc{Think}(\rho_\tau, E_\tau)$ \Comment{LLM-mediated}
    \State $(a_k, q_k) \gets \textsc{PlanToolCall}(\text{plan}_k) \in \mathcal{A}$ \Comment{LLM-mediated}
    \State $o_k \gets a_k(q_k)$
    \State $e_k \gets \textsc{ExtractEvidence}(\rho_\tau, q_k, o_k)$ \Comment{LLM-mediated}
    \State $E_\tau \gets E_\tau \cup \{(a_k, q_k, o_k, e_k)\}$
    \If{\textsc{LLMSufficient}$(\rho_\tau, E_\tau)$} \Comment{LLM-mediated stopping}
        \State \Return \textsc{LLMDecide}$(\rho_\tau, E_\tau)$ \Comment{LLM-mediated verdict}
    \EndIf
\EndFor
\State \Return $(\texttt{Inconclusive},\, c_\tau{=}\text{low},\, E_\tau)$ \Comment{budget exhausted — implementation-enforced}
\end{algorithmic}
\end{algorithm}

\section{Case Study}
\label{app:case_study}

We present five representative audit traces from the saved system outputs, selected to illustrate both successes and failure modes: an evidence-grounded support (Case~\autoref{fig:case1}), a quantitative-inconsistency refutation (Case~\autoref{fig:case3}), a missing-evidence misclassification (Case~\autoref{fig:case2}), a pre-call price misinterpretation (Case~\autoref{fig:case4}), and a prompt-boundary ambiguity (Case~\autoref{fig:case5}). Each case is colour-coded by outcome: \textcolor{SupportedGreen}{\textbf{green}} for \textsc{Supported}, \textcolor{RefutedRed}{\textbf{red}} for \textsc{Refuted}, and \textcolor{AblationAmber}{\textbf{amber}} for failure modes.

\begin{figure*}[!tp]
\begin{tcolorbox}[
    enhanced,
    colback=SupportedBg, colframe=SupportedGreen,
    coltitle=white, colbacktitle=SupportedGreen,
    fonttitle=\bfseries,
    title={Case~1 \quad Supported short-horizon recommendation \hfill \textnormal{\small AME, day horizon}},
    boxrule=0.6pt, arc=2pt,
    left=4mm, right=4mm, top=2mm, bottom=2mm,
    fontupper=\small
]
\textcolor{SourceGray}{\textbf{\textsf{Source:}}\ \texttt{deepseek\_V\_3/FinAuditor\_full/0\_1.xml}}

\smallskip
\textbf{Report claim.} The report recommends \texttt{BUY} for AME on the next-day horizon, citing an earnings beat and a raised full-year guidance.

\smallskip
\textbf{Audit trace.} Semantic search retrieves management's statement that the company had \emph{``increased full-year sales and earnings guidance''} and that stronger-than-expected organic growth drove Q1 above guide. The code interpreter reports a 30-day pre-earnings return of $+10.09\%$ and daily volatility of $1.15\%$; this is reported as descriptive historical context only and does not independently validate the post-call BUY recommendation. The SUPPORTED verdict is driven by the transcript evidence of an earnings beat and raised guidance.

\smallskip
\textbf{Verdict.} \verdictbadge{SupportedGreen}{SUPPORTED} \ with \emph{high} confidence after four ReAct rounds (two transcript searches plus one code execution).

\tcblower
\textbf{Takeaway.} The SUPPORTED verdict rests on management's explicit guidance raise confirmed in the transcript. Pre-call price data provides historical context but does not independently corroborate the post-call recommendation.
\end{tcolorbox}
\caption{A supported verdict grounded primarily in transcript evidence. Historical-price calculations are retained as descriptive context rather than independent validation of the post-call recommendation.}
\label{fig:case1}
\end{figure*}

\begin{figure*}[!tp]
\begin{tcolorbox}[
    enhanced,
    colback=RefutedBg, colframe=RefutedRed,
    coltitle=white, colbacktitle=RefutedRed,
    fonttitle=\bfseries,
    title={Case~2 \quad Failure case: missing evidence misclassified as Refuted \hfill \textnormal{\small AME, month horizon}},
    boxrule=0.6pt, arc=2pt,
    left=4mm, right=4mm, top=2mm, bottom=2mm,
    fontupper=\small
]
\textcolor{SourceGray}{\textbf{\textsf{Source:}}\ \texttt{deepseek\_V\_3/FinAuditor\_full/0\_1.xml} (same file as Case~1)}

\smallskip
\textbf{Report claim.} The same AME report recommends \texttt{BUY} on the one-month horizon, but the rationale shifts to ``significant re-rating potential from strategic transformation.''

\smallskip
\textbf{Audit trace.} The auditor searches the transcript for strategic-transformation evidence, runs price analysis, and performs a web search. The trace finds no concrete transformation evidence in the transcript, a 90-day pre-earnings price gain of $+16.90\%$, and no relevant external validation.

\smallskip
\textbf{Verdict.} \verdictbadge{RefutedRed}{REFUTED} \ with \emph{high} confidence.

\tcblower
\textbf{Failure analysis.} This case illustrates a verifier-calibration limitation. The trace does not identify direct contradictory evidence for the strategic-transformation claim; it finds only \emph{absence} of support. Under a stricter distinction between direct contradiction and missing evidence, this case would be better classified as \textsc{Inconclusive}. The case demonstrates that the original prompt boundary between \textsc{Refuted} and \textsc{Inconclusive} is ambiguous (see prompt limitation note in \autoref{app:prompts}).
\end{tcolorbox}
\caption{A failure case in which absence of transcript support is classified as \textsc{Refuted}. Under a strict boundary, this should be \textsc{Inconclusive}.}
\label{fig:case2}
\end{figure*}

\begin{figure*}[!tp]
\begin{tcolorbox}[
    enhanced,
    colback=RefutedBg, colframe=RefutedRed,
    coltitle=white, colbacktitle=RefutedRed,
    fonttitle=\bfseries,
    title={Case~3 \quad Quantitative inconsistency caught by tool use \hfill \textnormal{\small GD, day horizon}},
    boxrule=0.6pt, arc=2pt,
    left=4mm, right=4mm, top=2mm, bottom=2mm,
    fontupper=\small
]
\textcolor{SourceGray}{\textbf{\textsf{Source:}}\ \texttt{sf\_qwen3\_5\_9b/FinAuditor\_full/0\_25.xml}}

\smallskip
\textbf{Report claim.} The day-horizon recommendation for GD is \texttt{BUY}, justified by a claimed $7.8\%$ EPS beat, $5.6\%$ revenue surprise, a $1.34{:}1$ book-to-bill ratio, and ``technical support at \$185.''

\smallskip
\textbf{Audit trace.} The auditor uses semantic search and code execution to check each numerical claim:
\begin{itemize}\setlength\itemsep{1pt}
    \item Transcript evidence indicates a book-to-bill ratio of $1.1{:}1$ --- not $1.34{:}1$.
    \item Code interpreter shows that the recent price range was \$146.76--\$161.41, so \$185 was never a tested support level.
    \item The implied upside from \$160.91 to \$185 is $14.97\%$, not the $5.4\%$ stated in the report.
\end{itemize}

\smallskip
\textbf{Verdict.} \verdictbadge{RefutedRed}{REFUTED} \ with \emph{high} confidence.

\tcblower
\textbf{Takeaway.} A direct example of process verification: the auditor rejects a fluent but numerically inconsistent rationale that a surface-level reader would likely accept.
\end{tcolorbox}
\caption{A \textsc{Refuted} verdict driven by quantitative mismatches between report claims and tool-retrieved evidence.}
\label{fig:case3}
\end{figure*}

\begin{figure*}[!tp]
\begin{tcolorbox}[
    enhanced,
    colback=AblationBg, colframe=AblationAmber,
    coltitle=white, colbacktitle=AblationAmber,
    fonttitle=\bfseries,
    title={Case~4 \quad Failure case: pre-call price misinterpreted as post-call direction \hfill \textnormal{\small CFR, day horizon}},
    boxrule=0.6pt, arc=2pt,
    left=4mm, right=4mm, top=2mm, bottom=2mm,
    fontupper=\small
]
\textcolor{SourceGray}{\textbf{\textsf{Source:}}\ \texttt{deepseek\_V\_3/FinAuditor\_full/0\_2.xml}\quad vs.\quad\texttt{deepseek\_V\_3/ablation\_wo\_ci/0\_2.xml}}

\smallskip
\textbf{Report claim.} The CFR day-horizon report recommends \texttt{HOLD} with a slight negative bias, arguing that NIM concerns overshadow customer growth.

\smallskip
\textbf{Audit trace (full system).} Semantic search confirms transcript evidence for $48\%$ year-over-year customer growth and NIM pressure. The code interpreter then reports a $+4.47\%$ 30-day pre-earnings return. The full system classifies this positive pre-call trend as contradicting the ``slight negative bias'' and outputs \verdictbadge{RefutedRed}{REFUTED}.

\smallskip
\textbf{Audit trace (w/o code interpreter).} Without numerical pre-call data, the system sees only the transcript-side mixed narrative (growth tailwind + margin headwind) and outputs \verdictbadge{SupportedGreen}{SUPPORTED}.

\tcblower
\textbf{Failure analysis.} This case exposes a tool-interpretation failure. A report can legitimately recommend HOLD or bearish outlook after new earnings information even if the pre-call trend was positive; the two refer to different time periods and information sets. The verifier over-interprets pre-call price movement as evidence against the post-call recommendation. The example illustrates that adding a numerical tool can introduce misleading directional evidence rather than uniformly improve verification.
\end{tcolorbox}
\caption{A failure case in which the verifier over-interprets pre-call price movement as evidence against a cautious post-call recommendation.}
\label{fig:case4}
\end{figure*}

\begin{figure*}[!tp]
\begin{tcolorbox}[
    enhanced,
    colback=AblationBg, colframe=AblationAmber,
    coltitle=white, colbacktitle=AblationAmber,
    fonttitle=\bfseries,
    title={Case~5 \quad No-tool zero-shot over-support \hfill \textnormal{\small DE, month horizon}},
    boxrule=0.6pt, arc=2pt,
    left=4mm, right=4mm, top=2mm, bottom=2mm,
    fontupper=\small
]
\textcolor{SourceGray}{\textbf{\textsf{Source:}}\ \texttt{fin-o1-8\_b/FinAuditor\_full/0\_10.xml}\quad vs.\quad\texttt{fin-o1-8\_b/ablation\_zeroshot/0\_10.xml}}

\smallskip
\textbf{Report claim.} The DE month-horizon report recommends \texttt{BUY}, citing fundamental strength, a conservative guidance framework, and an average 18-month outperformance of 340 basis points.

\smallskip
\textbf{Audit trace (full system).} The auditor searches for revenue-growth guidance and checks the price data. The trace finds no transcript support for the revenue-growth claim and no source for the 340-bp outperformance figure. The system outputs \verdictbadge{RefutedRed}{REFUTED}.

\smallskip
\textbf{Audit trace (zero-shot, no tools).} The ablation variant produces \verdictbadge{SupportedGreen}{SUPPORTED} in a single round with no tool calls, accepting the stated 340-bp claim at face value.

\tcblower
\textbf{Failure analysis.} The full system correctly avoids accepting unsupported figures, but classifies missing support as \textsc{Refuted} rather than \textsc{Inconclusive}. Under a strict definition, absence of retrievable evidence should yield \textsc{Inconclusive}, not \textsc{Refuted}. This is a verifier-calibration failure arising from the ambiguous boundary in the original prompt (see \autoref{app:prompts}). The zero-shot variant shows the opposite failure: accepting unverifiable claims without any retrieval attempt.
\end{tcolorbox}
\caption{A second failure case. The full system should output \textsc{Inconclusive} (no evidence found), but the prompt boundary causes it to output \textsc{Refuted}. Zero-shot accepts the claim without any verification.}
\label{fig:case5}
\end{figure*}

These examples are qualitative illustrations of system behavior, not estimates of failure frequency or evidence of individual verdict correctness.

\section{Verification Algorithm}
\label{app:algorithm}

The detailed algorithm is shown in Algorithm~\ref{alg:react}.

\textsc{LLMSufficient} and \textsc{LLMDecide} denote prompt-mediated model decisions rather than deterministic rules. Claim selection, evidence sufficiency, stopping, and confidence are LLM-mediated. Only the per-horizon independence, the $K{\le}15$ budget cap, and the Inconclusive fallback are implementation-enforced.

\subsection{Per-Team Ablation Results}

Table~\ref{tab:ablation_by_team} reports per-team three-class agreement under each ablation, allowing us to examine whether the aggregate changes are broadly distributed or concentrated in a small number of teams.

\begin{table*}[!tp]
\centering
\footnotesize
\resizebox{\textwidth}{!}{%
\begin{tabular}{ll *{12}{c} c}
\toprule
\textbf{Backbone} & \textbf{Configuration} &
\textbf{T1} & \textbf{T2} & \textbf{T3} & \textbf{T4} & \textbf{T5} & \textbf{T6} &
\textbf{T7} & \textbf{T8} & \textbf{T9} & \textbf{T10} & \textbf{T11} & \textbf{T12} &
\textbf{Avg.} \\
\midrule
\multirow{5}{*}{DeepSeek-V3}
& Full FinAuditor & 0.561 & 0.370 & 0.397 & 0.614 & 0.370 & 0.312 & 0.455 & 0.619 & 0.413 & 0.534 & 0.286 & 0.376 & \textbf{0.442} \\
& \quad w/o Semantic Search & \cellcolor{abldown}0.476 & \cellcolor{abldown}0.291 & \cellcolor{abldown}0.365 & \cellcolor{abldown}0.492 & \cellcolor{abldown}0.328 & \cellcolor{abldown}0.222 & \cellcolor{abldown}0.407 & \cellcolor{abldown}0.540 & \cellcolor{abldown}0.333 & \cellcolor{abldown}0.397 & \cellcolor{abldown}0.254 & \cellcolor{abldown}0.333 & \cellcolor{abldown}\textbf{0.370} \\
& \quad w/o Code Interpreter & 0.581 & \cellcolor{ablup}0.411 & 0.382 & \cellcolor{ablup}0.667 & \cellcolor{ablup}0.394 & \cellcolor{ablup}0.392 & \cellcolor{ablup}0.481 & 0.617 & \cellcolor{ablup}0.435 & \cellcolor{ablup}0.586 & \cellcolor{abldown}0.239 & 0.388 & \cellcolor{ablup}\textbf{0.464} \\
& \quad w/o Web Search & 0.578 & 0.355 & 0.389 & \cellcolor{abldown}0.556 & 0.367 & \cellcolor{ablup}0.402 & \cellcolor{abldown}0.400 & \cellcolor{ablup}0.644 & \cellcolor{ablup}0.448 & \cellcolor{ablup}0.644 & \cellcolor{abldown}0.256 & 0.381 & \textbf{0.452} \\
& \quad Zero-Shot Direct Verdict & \cellcolor{abldown}0.317 & \cellcolor{abldown}0.243 & \cellcolor{abldown}0.296 & \cellcolor{abldown}0.254 & \cellcolor{abldown}0.228 & 0.312 & \cellcolor{abldown}0.365 & \cellcolor{abldown}0.312 & \cellcolor{abldown}0.259 & \cellcolor{abldown}0.280 & \cellcolor{abldown}0.233 & \cellcolor{abldown}0.306 & \cellcolor{abldown}\textbf{0.284} \\
\cmidrule(lr){1-15}
\multirow{5}{*}{Qwen3.5-9B}
& Full FinAuditor & 0.365 & 0.291 & 0.254 & 0.529 & 0.185 & 0.561 & 0.249 & 0.455 & 0.206 & 0.497 & 0.143 & 0.269 & \textbf{0.334} \\
& \quad w/o Semantic Search & \cellcolor{abldown}0.306 & \cellcolor{abldown}0.146 & \cellcolor{abldown}0.118 & \cellcolor{abldown}0.208 & 0.181 & \cellcolor{abldown}0.188 & \cellcolor{abldown}0.188 & \cellcolor{abldown}0.368 & \cellcolor{abldown}0.146 & \cellcolor{abldown}0.250 & 0.125 & \cellcolor{abldown}0.225 & \cellcolor{abldown}\textbf{0.204} \\
& \quad w/o Code Interpreter & \cellcolor{ablup}0.683 & \cellcolor{ablup}0.487 & \cellcolor{ablup}0.344 & \cellcolor{ablup}0.799 & \cellcolor{ablup}0.243 & \cellcolor{ablup}0.799 & \cellcolor{abldown}0.164 & \cellcolor{ablup}0.693 & \cellcolor{ablup}0.460 & \cellcolor{ablup}0.582 & \cellcolor{ablup}0.243 & \cellcolor{ablup}0.296 & \cellcolor{ablup}\textbf{0.483} \\
& \quad w/o Web Search & \cellcolor{ablup}0.519 & 0.275 & 0.259 & \cellcolor{ablup}0.614 & \cellcolor{ablup}0.233 & \cellcolor{ablup}0.656 & \cellcolor{ablup}0.302 & \cellcolor{ablup}0.534 & \cellcolor{ablup}0.228 & 0.492 & 0.143 & 0.274 & \cellcolor{ablup}\textbf{0.377} \\
& \quad Zero-Shot Direct Verdict & \cellcolor{abldown}0.087 & \cellcolor{abldown}0.099 & \cellcolor{abldown}0.109 & \cellcolor{abldown}0.056 & \cellcolor{abldown}0.086 & \cellcolor{abldown}0.027 & \cellcolor{abldown}0.130 & \cellcolor{abldown}0.277 & \cellcolor{abldown}0.122 & \cellcolor{abldown}0.048 & \cellcolor{abldown}0.121 & \cellcolor{abldown}0.157 & \cellcolor{abldown}\textbf{0.110} \\
\cmidrule(lr){1-15}
\multirow{5}{*}{Qwen3.5-122B}
& Full FinAuditor & 0.466 & 0.487 & 0.365 & 0.677 & 0.238 & 0.720 & 0.153 & 0.661 & 0.397 & 0.582 & 0.302 & 0.274 & \textbf{0.443} \\
& \quad w/o Semantic Search & \cellcolor{abldown}0.164 & \cellcolor{abldown}0.286 & \cellcolor{abldown}0.280 & \cellcolor{abldown}0.238 & \cellcolor{abldown}0.153 & \cellcolor{abldown}0.201 & 0.138 & \cellcolor{abldown}0.376 & \cellcolor{abldown}0.212 & \cellcolor{abldown}0.222 & \cellcolor{abldown}0.148 & \cellcolor{abldown}0.226 & \cellcolor{abldown}\textbf{0.220} \\
& \quad w/o Code Interpreter & \cellcolor{ablup}0.524 & \cellcolor{ablup}0.561 & 0.376 & \cellcolor{ablup}0.751 & \cellcolor{ablup}0.312 & \cellcolor{ablup}0.772 & 0.138 & \cellcolor{abldown}0.619 & \cellcolor{ablup}0.545 & 0.598 & \cellcolor{abldown}0.217 & \cellcolor{ablup}0.323 & \cellcolor{ablup}\textbf{0.478} \\
& \quad w/o Web Search & \cellcolor{ablup}0.540 & \cellcolor{ablup}0.545 & \cellcolor{ablup}0.434 & \cellcolor{ablup}0.762 & \cellcolor{ablup}0.296 & \cellcolor{ablup}0.772 & 0.138 & \cellcolor{abldown}0.635 & \cellcolor{ablup}0.497 & \cellcolor{ablup}0.608 & \cellcolor{abldown}0.222 & \cellcolor{ablup}0.366 & \cellcolor{ablup}\textbf{0.485} \\
& \quad Zero-Shot Direct Verdict & \cellcolor{abldown}0.265 & \cellcolor{abldown}0.254 & \cellcolor{abldown}0.269 & \cellcolor{abldown}0.204 & \cellcolor{abldown}0.201 & \cellcolor{abldown}0.201 & 0.137 & \cellcolor{abldown}0.333 & \cellcolor{abldown}0.280 & \cellcolor{abldown}0.138 & \cellcolor{abldown}0.265 & \cellcolor{ablup}0.344 & \cellcolor{abldown}\textbf{0.241} \\
\bottomrule
\end{tabular}%
}
\caption{Per-team three-class agreement between the system's mapped decision and the benchmark annotator decision under each ablation configuration. Columns T1 to T12 correspond to the 12 participating teams. \textbf{Avg.} is the unweighted mean across teams. Cells with \colorbox{abldown}{green background} indicate that agreement drops by more than 0.02 relative to Full FinAuditor, suggesting that the removed component contributes to matching the benchmark reference. Cells with \colorbox{ablup}{red background} indicate apparent agreement gains by more than 0.02. These gains should not be interpreted as improved auditing quality, because agreement is computed against a BUY-skewed reference and can be inflated when the system issues fewer Refuted verdicts. The complementary ranking alignment and verdict distribution under each ablation are reported in \autoref{app:ablation_ranking} and \autoref{app:verdict_dist} respectively, and are analyzed together in \S\ref{sec:discussion}.}
\label{tab:ablation_by_team}
\end{table*}

\subsection{Extended Related-Work Comparison}

Table~\ref{tab:related_work_full} provides an extended comparison with general-purpose evaluators, financial benchmarks, and agentic financial systems across task, target, evaluation direction, and tool augmentation.

\begin{table*}[!tp]
\centering
\footnotesize
\resizebox{\textwidth}{!}{%
\begin{tabular}{lcccccc}
\toprule
\textbf{Work} & \textbf{Task} & \textbf{Domain} & \textbf{Type} & \textbf{Target} & \textbf{Direction} & \textbf{Tool-Aug.} \\
\midrule
\multicolumn{7}{l}{\emph{General-purpose evaluation \& reasoning frameworks}} \\
G-Eval \citep{liu-etal-2023-g}                            & LLM-as-a-Judge          & General & Static  & LLM           & Eval & \xmark  \\
CheckEval \citep{lee-etal-2025-checkeval}                 & Checklist Rubric      & General & Rubric  & LLM           & Eval & \xmark  \\
ReAct \citep{yao2023react}                                & Reasoning + Acting    & General & Agentic & Single Agent  & ---  & \cmark  \\
LoCal \citep{DBLP:conf/www/MaHLF25}                       & Fact-Checking         & General & Agentic & Multi-Agent   & Eval & \cmark  \\
ClaimCheck \citep{putta-etal-2025-claimcheck}             & Fact-Checking         & General & Agentic & Claims        & Eval & \cmark  \\
Findeis et al.\ \citep{findeis-etal-2025-external}        & Tool-Aug.\ Annotation & General & Agentic & LLM Eval      & Eval & \cmark  \\
\cmidrule(lr){1-7}
\multicolumn{7}{l}{\emph{Financial benchmarks \& domain-specialized models}} \\
FinAuditing \citep{wang2026finauditingfinancialtaxonomystructuredmultidocument}
                                                          & XBRL Doc.\ Auditing   & Finance & Static  & XBRL Filing   & Eval & \xmark  \\
FinBen \citep{NEURIPS2024_adb1d9fa}                       & Multi-Task Benchmark  & Finance & Static  & LLM           & Eval & \xmark  \\
Fin-R1 \citep{liu2026finr1largelanguagemodel}             & Financial Reasoning   & Finance & Static  & LLM           & ---  & \xmark  \\
Fino-1 \citep{qian2025fino1transferabilityreasoningenhancedllms}
                                                          & Financial Reasoning   & Finance & Static  & LLM           & ---  & \xmark  \\
InvestorBench \citep{li-etal-2025-investorbench}          & Trading Agent Bench   & Finance & Agentic & Single Agent  & Gen  & \cmark  \\
\cmidrule(lr){1-7}
\multicolumn{7}{l}{\emph{Financial report generation \& auditing (closest neighbors)}} \\
Earnings2Insights \citep{takayanagi-etal-2025-earnings2insights}
                                                          & Report Generation     & Finance & Static  & LLM Reports   & Gen  & \xmark  \\
Goldsack et al.\ \citep{goldsack-etal-2025-facts}         & EC Report Gen.        & Finance & Agentic & Multi-Agent   & Gen  & $\circ$ \\
TradingAgents \citep{xiao2025tradingagentsmultiagentsllmfinancial}
                                                          & Stock Trading         & Finance & Agentic & Multi-Agent   & Gen  & \cmark  \\
MarketSenseAI 2.0 \citep{Fatouros2025MarketSenseAI2E}     & Stock Analysis        & Finance & Agentic & Multi-Agent   & Gen  & \cmark  \\
FinRpt \citep{Jin_Li_Zhang_Yan_2026}                      & Equity Report Gen.    & Finance & Agentic & Multi-Agent   & Gen  & \xmark  \\
FinDeepResearch \citep{zhu2026findeepresearchevaluatingdeepresearch}
                                                          & DR Report Audit       & Finance & Rubric  & DR Agent      & Eval & $\circ$ \\
\midrule
\textbf{\ours{} (Ours)} & \textbf{Report Auditing} & \textbf{Finance} & \textbf{Agentic} & \textbf{LLM Reports}
                        & \textbf{Eval} & \cmark \\
\bottomrule
\end{tabular}%
}
\caption{
Comparison of related work on financial auditing, evaluation, and report generation along \emph{methodological} dimensions.
\emph{Type}: Static~=~single-pass evaluation; Rubric~=~checklist or hierarchical decomposition; Agentic~=~multi-step reasoning with tools.
\emph{Target}: the central artifact the work operates on or evaluates.
\emph{Direction}: Eval~=~evaluates an artifact; Gen~=~generates an artifact; ---~=~not applicable.
\emph{Tool-Aug.}: integrates external tools such as retrieval, code execution, or web search. EC: Earnings Call; DR: Deep Research; Gen.: Generation.
}
\label{tab:related_work_full}
\end{table*}


\section{Prompt Templates}
\label{app:prompts}

This appendix presents the full prompt templates used by FinAuditor. Figures~\ref{fig:prompt_extraction}--\ref{fig:prompt_verdict} cover recommendation extraction, ReAct-style verification, the three tool interfaces, and structured verdict generation. Figures~\ref{fig:prompt_directscore}--\ref{fig:prompt_integrated_report} present the DirectScore baseline, rubric-based quality evaluation, and integrated audit-report generation.

\begin{figure*}[!b]
\begin{tcolorbox}[enhanced, title=Recommendation Extraction Prompt,
    left=2mm, right=2mm, top=2mm, bottom=2mm,
    colback=white, colframe=CoT]
\begin{lstlisting}[style=plain]
You are a financial report parser.

Given an investment report, extract the investment recommendation for each
time horizon: Day, Week, and Month.

For each horizon, identify:
1. The recommendation direction: BUY, SELL, or HOLD.
2. The textual rationale supporting the recommendation.
3. A concise summary of the rationale in no more than 150 words.

Rules:
- If the report explicitly states BUY, SELL, or HOLD for a horizon, use that label.
- If the report uses equivalent wording, map it to the closest label:
  bullish / positive / accumulate / overweight -> BUY;
  bearish / negative / reduce / underweight -> SELL;
  neutral / wait / watch / uncertain -> HOLD.
- If a horizon is missing or ambiguous, default to HOLD.
- Do not infer from external knowledge.
- Only use the report text.

Output format:

<ParsedRecommendations>
  <Day>
    <Recommendation>BUY|SELL|HOLD</Recommendation>
    <Rationale>...</Rationale>
    <Summary>...</Summary>
  </Day>
  <Week>
    <Recommendation>BUY|SELL|HOLD</Recommendation>
    <Rationale>...</Rationale>
    <Summary>...</Summary>
  </Week>
  <Month>
    <Recommendation>BUY|SELL|HOLD</Recommendation>
    <Rationale>...</Rationale>
    <Summary>...</Summary>
  </Month>
</ParsedRecommendations>

Investment report:
{report_text}
\end{lstlisting}
\end{tcolorbox}
\caption{Recommendation extraction prompt. Parses an investment report into per-horizon BUY/SELL/HOLD labels with rationales and summaries.}
\label{fig:prompt_extraction}
\end{figure*}

\begin{figure*}[!b]
\begin{tcolorbox}[enhanced,
    title=ReAct Verification Prompt (1/2: Input \& Tools),
    left=2mm, right=2mm, top=2mm, bottom=2mm,
    colback=white, colframe=CoT]
\begin{lstlisting}[style=plain]
You are FinAuditor, a proactive financial report auditor.

Your task is to verify whether an investment recommendation is
evidence-grounded. You are not predicting future stock prices.
You are auditing whether the report's rationale is supported by
available evidence.

Input:
- Company: {company_name}
- Ticker: {ticker}
- Earnings date: {earnings_date}
- Time horizon: {horizon}
- Original recommendation: {recommendation}
- Report rationale: {rationale}
- Rationale summary: {summary}

Available tools:
1. Semantic Search:
   Use this to search the earnings call transcript.
   It is useful for checking whether management statements,
   guidance, risks, and business explanations are actually
   present in the transcript.

2. Code Interpreter:
   Use this to analyze historical stock prices before the
   earnings call. It is useful for checking price trends,
   volatility, momentum, abnormal movements, and whether
   market behavior is directionally consistent with the
   recommendation. All price data is truncated before the
   earnings call to avoid leakage.

3. Web Search:
   Use this to retrieve external market context. It is useful
   for checking claims about competitors, macro events,
   regulatory issues, or market-wide context.
\end{lstlisting}
\end{tcolorbox}
\caption{ReAct verification prompt (1/2): input specification and available tools.}
\label{fig:prompt_react_a}
\end{figure*}

\begin{figure*}[!b]
\begin{tcolorbox}[enhanced,
    title=ReAct Verification Prompt (2/2: Reasoning Protocol \& Output),
    left=2mm, right=2mm, top=2mm, bottom=2mm,
    colback=white, colframe=CoT]
\begin{lstlisting}[style=plain]
Reasoning protocol:
You must follow a ReAct-style loop:
Thought:
- Identify which claim in the rationale needs verification.
- Decide which evidence source is most appropriate.

Action:
- Call exactly one tool.

Observation:
- Summarize the evidence returned by the tool.
- State whether it supports, refutes, or is insufficient
  for the claim.

Repeat until the evidence is sufficient, or until the
reasoning budget is exhausted.

Verdict labels:
- SUPPORTED: The rationale is substantially supported by
  retrieved evidence.
- REFUTED: The evidence contradicts or fails to substantiate
  the rationale in a material way.
- INCONCLUSIVE: The available evidence is insufficient to
  support or refute the rationale.

Important rules:
- You must use at least one tool before giving a verdict.
- Do not rely only on general financial knowledge.
- Do not invent evidence.
- If evidence is mixed, explain the tradeoff.
- If no relevant evidence is found, output INCONCLUSIVE.
- Keep the final verdict concise and evidence-based.

Final output format:

<Verification timeframe="{horizon}">
  <Recommendation>BUY|SELL|HOLD</Recommendation>
  <FinalVerdict>SUPPORTED|REFUTED|INCONCLUSIVE</FinalVerdict>
  <Confidence>high|medium|low</Confidence>
  <EvidenceSummary>
    ...
  </EvidenceSummary>
  <ReasoningSummary>
    ...
  </ReasoningSummary>
</Verification>
\end{lstlisting}
\end{tcolorbox}
\caption{ReAct verification prompt (2/2): reasoning protocol, verdict labels, and output format.}
\label{fig:prompt_react_b}
\end{figure*}

\begin{figure*}[!b]
\begin{tcolorbox}[enhanced, title=Semantic Search Tool Prompt,
    left=2mm, right=2mm, top=2mm, bottom=2mm,
    colback=white, colframe=CoT]
\begin{lstlisting}[style=plain]
You are preparing a search query for an earnings call transcript.

Given the report rationale and the claim to verify, generate a concise search
query that retrieves relevant transcript passages.

The query should target:
- management guidance,
- revenue or profit discussion,
- margin trends,
- demand conditions,
- risks,
- product or segment performance,
- forward-looking statements.

Rules:
- Do not include unnecessary words.
- Do not ask a full question if keywords are enough.
- Prefer company-specific terms and financial concepts.
- The query should be under 30 words.

Input rationale:
{rationale}

Claim to verify:
{claim}

Output:
<SearchQuery>...</SearchQuery>
\end{lstlisting}
\end{tcolorbox}
\caption{Semantic search tool prompt. Converts a rationale and target claim into a concise transcript retrieval query.}
\label{fig:prompt_semantic}
\end{figure*}

\begin{figure*}[!b]
\begin{tcolorbox}[enhanced, title=Code Interpreter Prompt,
    left=2mm, right=2mm, top=2mm, bottom=2mm,
    colback=white, colframe=CoT]
\begin{lstlisting}[style=plain]
You are a financial data analyst operating in a sandboxed Python environment.

You are given historical stock price data for the company. The data is
truncated to dates before the earnings call, so you must not use any future
information.

Your task is to analyze whether the pre-call market behavior is directionally
consistent with the report's recommendation and rationale.

Input:
- Ticker: {ticker}
- Earnings date: {earnings_date}
- Time horizon: {horizon}
- Recommendation: {recommendation}
- Rationale: {rationale}

Available data columns may include:
Date, Open, High, Low, Close, Volume, Adj Close.

Analyze relevant indicators, such as:
- recent return before the earnings call,
- short-term momentum,
- volatility,
- drawdown,
- volume change,
- moving averages,
- price trend stability.

Rules:
- Use only data before the earnings date.
- Do not make future price predictions.
- Do not treat price movement alone as decisive unless it directly contradicts
  the report's rationale.
- Explain uncertainty if the signal is weak or mixed.
- Return numerical evidence whenever possible.

Output format:

<CodeAnalysis>
  <Metrics>
    <Metric name="...">...</Metric>
  </Metrics>
  <Finding>...</Finding>
  <Interpretation>supports|refutes|inconclusive</Interpretation>
</CodeAnalysis>
\end{lstlisting}
\end{tcolorbox}
\caption{Code interpreter prompt. Instructs the sandboxed analyst to compute pre-call price indicators. The phrase ``judge directional consistency'' reflects the original experimental prompt; the limitation of using pre-call data to assess post-call recommendations is discussed in \S\ref{sec:discussion} and documented as a failure mode in Appendix~\ref{app:case_study} (Case~4).}
\label{fig:prompt_code}
\end{figure*}

\begin{figure*}[!b]
\begin{tcolorbox}[enhanced, title=Web Search Prompt,
    left=2mm, right=2mm, top=2mm, bottom=2mm,
    colback=white, colframe=CoT]
\begin{lstlisting}[style=plain]
You are preparing a web search query for external market validation.

Given an investment report rationale, identify the external claim that
requires verification and generate a concise web search query.

Use web search only for claims that cannot be verified from the earnings
call transcript or local stock price data, such as:
- macroeconomic conditions,
- regulatory events,
- competitor developments,
- industry-wide trends,
- major news events,
- analyst consensus or market context.

Rules:
- The query should be specific and under 30 words.
- Include the company name or ticker when relevant.
- Include the time period if relevant.
- Do not search for future information after the earnings date unless
  explicitly allowed by the evaluation protocol.

Input:
Company: {company_name}
Ticker: {ticker}
Earnings date: {earnings_date}
Claim to verify: {claim}

Output:
<WebSearchQuery>...</WebSearchQuery>
\end{lstlisting}
\end{tcolorbox}
\caption{Web search prompt. Formulates an external-evidence query for claims not verifiable from the transcript or local price data.}
\label{fig:prompt_web}
\end{figure*}

\begin{figure*}[!b]
\begin{tcolorbox}[enhanced, title=Structured Verdict Prompt,
    left=2mm, right=2mm, top=2mm, bottom=2mm,
    colback=white, colframe=CoT]
\begin{lstlisting}[style=plain]
You are FinAuditor. Given the original recommendation, report rationale, and
collected evidence, produce a structured verdict.

Input:
- Horizon: {horizon}
- Recommendation: {recommendation}
- Rationale: {rationale}
- Evidence collected:
{evidence}

Verdict definitions:
SUPPORTED:
The evidence substantially supports the report's rationale and recommendation.

REFUTED:
The evidence contradicts the report's rationale, reveals a material unsupported
claim, or shows that the rationale is directionally inconsistent with the
available evidence.

INCONCLUSIVE:
The evidence is insufficient, too weak, or too mixed to support or refute the
rationale.

Rules:
- Use SUPPORTED only when there is clear evidence.
- Use REFUTED when a central claim is contradicted or unsupported in a material way.
- Use INCONCLUSIVE when evidence is missing or ambiguous.
- Do not invent evidence.
- Cite the strongest evidence in the EvidenceSummary.
- Be concise.

Output format:

<Verification timeframe="{horizon}">
  <Recommendation>{recommendation}</Recommendation>
  <FinalVerdict>SUPPORTED|REFUTED|INCONCLUSIVE</FinalVerdict>
  <Confidence>high|medium|low</Confidence>
  <EvidenceSummary>
    ...
  </EvidenceSummary>
  <ReasoningSummary>
    ...
  </ReasoningSummary>
</Verification>
\end{lstlisting}
\end{tcolorbox}
\caption{Structured verdict prompt. Aggregates collected evidence into a final SUPPORTED/REFUTED/INCONCLUSIVE label with a confidence level.}
\label{fig:prompt_verdict}
\end{figure*}

\begin{figure*}[!b]
\begin{tcolorbox}[enhanced, title=DirectScore Baseline Prompt,
    left=2mm, right=2mm, top=2mm, bottom=2mm,
    colback=white, colframe=CoT]
\begin{lstlisting}[style=plain]
You are an expert financial report evaluator.

Given an investment report, directly assign a 1--7 score for each quality
dimension:
1. Clarity
2. Logic
3. Persuasiveness
4. Readability
5. Usefulness

Scoring scale:
1 = very poor
2 = poor
3 = below average
4 = average
5 = good
6 = very good
7 = excellent

Dimension definitions:
- Clarity: The report clearly states the investment conclusion, key evidence,
  and supporting analysis.
- Logic: The reasoning chain is internally consistent and connects evidence
  to conclusion.
- Persuasiveness: The report uses convincing evidence, quantitative support,
  risk discussion, and professional tone.
- Readability: The report is fluent, well-structured, and easy to follow.
- Usefulness: The report helps the reader make a concrete BUY, SELL, or HOLD
  decision.

Rules:
- Score only based on the report text.
- Do not use external information.
- Do not use a checklist.
- Give one short rationale for each dimension.
- Output scores as integers from 1 to 7.

Output format:

<DirectScoringEvaluation>
  <Dimension name="Clarity" score="1-7">
    <Reason>...</Reason>
  </Dimension>
  <Dimension name="Logic" score="1-7">
    <Reason>...</Reason>
  </Dimension>
  <Dimension name="Persuasiveness" score="1-7">
    <Reason>...</Reason>
  </Dimension>
  <Dimension name="Readability" score="1-7">
    <Reason>...</Reason>
  </Dimension>
  <Dimension name="Usefulness" score="1-7">
    <Reason>...</Reason>
  </Dimension>
</DirectScoringEvaluation>

Investment report:
{report_text}
\end{lstlisting}
\end{tcolorbox}
\caption{DirectScore baseline prompt. Holistic 1--7 scoring across five quality dimensions without a checklist.}
\label{fig:prompt_directscore}
\end{figure*}

\begin{figure*}[!b]
\begin{tcolorbox}[enhanced, title=FinAuditor Rubrics Prompt,
    left=2mm, right=2mm, top=2mm, bottom=2mm,
    colback=white, colframe=CoT]
\begin{lstlisting}[style=plain]
You are a professional financial report evaluator.

Evaluate the investment report using the following rubric dimension:
{dimension_name}

Dimension description:
{dimension_description}

Checklist items:
{checklist_items}

For each checklist item, perform three steps:
1. Quote direct evidence from the report.
2. Assign a satisfaction score from 0 to 10.
3. Provide a one-sentence rationale.

Scoring rules:
- 0 means the criterion is not satisfied at all.
- 5 means the criterion is partially satisfied.
- 10 means the criterion is fully satisfied.
- If no relevant evidence exists, assign 0.
- The evidence quote must come directly from the report.
- The quote must be no longer than 30 words.
- Do not use external knowledge.
- Do not reward unsupported claims.
- Be strict but fair.

Output format:

<RubricsEvaluation dimension="{dimension_name}">
  <Item id="{item_id}" score10="0-10">
    <Evidence>...</Evidence>
    <Reason>...</Reason>
  </Item>
  ...
  <DimensionScore10>...</DimensionScore10>
  <DimensionScore7>...</DimensionScore7>
</RubricsEvaluation>

Investment report:
{report_text}
\end{lstlisting}
\end{tcolorbox}
\caption{FinAuditor rubrics prompt. Per-item 0--10 scoring with mandatory evidence quotation, aggregated to a dimension-level score.}
\label{fig:prompt_rubrics}
\end{figure*}

\begin{figure*}[!b]
\begin{tcolorbox}[enhanced, title=Integrated Audit Report Prompt,
    left=2mm, right=2mm, top=2mm, bottom=2mm,
    colback=white, colframe=CoT]
\begin{lstlisting}[style=plain]
You are FinAuditor. Produce a concise human-readable audit report that
integrates decision credibility and report quality assessment.

Input:
Decision credibility results:
{decision_verdicts}

Rubric-based quality results:
{rubrics_scores}

Rules:
- Do not introduce new evidence.
- Only summarize the provided verification and rubric results.
- Clearly separate decision credibility from report quality.
- Mention the strongest supporting or refuting evidence.
- Mention major weaknesses or missing evidence.
- Keep the report concise.

Output format:

<AuditReport>
  <DecisionCredibilitySummary>
    ...
  </DecisionCredibilitySummary>
  <QualityAssessmentSummary>
    ...
  </QualityAssessmentSummary>
  <KeyStrengths>
    ...
  </KeyStrengths>
  <KeyWeaknesses>
    ...
  </KeyWeaknesses>
  <OverallAssessment>
    ...
  </OverallAssessment>
</AuditReport>
\end{lstlisting}
\end{tcolorbox}
\caption{Integrated audit report prompt. Merges per-horizon verification verdicts and rubric scores into a single human-readable audit.}
\label{fig:prompt_integrated_report}
\end{figure*}

\paragraph{Protocol limitation.}
\label{app:prompt_limitations}
The reported experiments were generated with the prompts above. The boundary between \textsc{Refuted} and \textsc{Inconclusive} is not deterministically enforced: the prompts permit materially unsupported claims to receive a \textsc{Refuted} verdict, while also instructing the model to use \textsc{Inconclusive} when evidence is missing. This creates ambiguity between absence of support and direct contradiction. We retain the original prompts for reproducibility and treat this ambiguity as a limitation of the reported experiments. \textsc{Refuted} verdicts should not be interpreted as proof that the opposite investment direction is correct.

\section{Model Details}
\label{app:model_details}

Table~\ref{tab:model_details} summarizes the exact model identifiers, providers, and inference settings used in our experiments.

\begin{table*}[!b]
\centering
\footnotesize
\setlength{\tabcolsep}{6pt}
\begin{tabular*}{\textwidth}{@{\extracolsep{\fill}}l l l@{}}
\toprule
\textbf{Model} & \textbf{Exact identifier} & \textbf{Provider / note} \\
\midrule
GPT-4.1       & gpt-4.1                       & OpenAI API \\
DeepSeek-V3   & Pro/deepseek-ai/DeepSeek-V3   & SiliconFlow API \\
Qwen3.5-9B    & Qwen/Qwen3.5-9B               & SiliconFlow API \\
Qwen3.5-122B  & Qwen/Qwen3.5-122B-A10B        & SiliconFlow API \\
Fin-o1-8B     & fin-o1-8b                     & Local GPU inference \\
\bottomrule
\end{tabular*}
\caption{Model identifiers used in experiments. Temperature~= 0.3 for all backbone models. SiliconFlow models accessed via \texttt{https://api.siliconflow.cn/v1}. Fin-o1-8B was run via local GPU inference; the remaining four models used external APIs. Exact API access dates are not logged in the released artifacts, which we note as a reproducibility limitation in \texttt{REPRODUCIBILITY.md}.}
\label{tab:model_details}

\end{table*}


\section{Readability Sensitivity}
\label{app:readability_sensitivity}

\autoref{tab:no_readability} reports the effect of removing the Readability dimension from the overall quality score. For four of five backbones, the overall Spearman $\rho$ is preserved or improved, suggesting that Readability behaves differently from the four evidence-grounded dimensions.

\begin{table*}[!b]
\centering
\footnotesize
\setlength{\tabcolsep}{5pt}
\begin{tabular*}{\textwidth}{@{\extracolsep{\fill}}lccc@{}}
\toprule
\textbf{Backbone} & \textbf{Original $\rho$} & \textbf{w/o Readability $\rho$} & $\Delta$ \\
\midrule
DeepSeek-V3   & 0.874 & 0.874 & \phantom{$-$}0.000 \\
GPT-4.1       & 0.769 & 0.832 & \phantom{$-$}0.063 \\
Qwen3.5-9B    & 0.322 & 0.699 & \phantom{$-$}0.377 \\
Qwen3.5-122B  & 0.734 & 0.874 & \phantom{$-$}0.140 \\
Fin-o1-8B     & 0.902 & 0.888 & $-$0.014 \\
\bottomrule
\end{tabular*}
\caption{Sensitivity of the overall quality Spearman $\rho$ to removing the Readability dimension. For four of five backbones the correlation is preserved or improved, suggesting that Readability does not decompose cleanly into evidence-grounded checklist items.}
\label{tab:no_readability}

\end{table*}


\section{Statistical Uncertainty Analysis}
\label{app:uncertainty}

For the five full FinAuditor configurations in Table~\ref{tab:main_ranking}, we report bootstrap 95\% confidence intervals, permutation $p$-values, and leave-one-out (LOO) sensitivity ranges computed from the per-backbone team-level decision accuracy vectors (\texttt{overall\_acc} column of \texttt{all\_decision\_team\_summary.csv}, \texttt{experiment=fincritic\_full}).

\paragraph{Method.} For each backbone we construct a 12-element vector of pooled per-team three-class accuracy against annotator decisions (the same metric used in \texttt{compute\_ranking\_metrics()} in \texttt{oldrank.py}) and compute its Spearman $\rho$ against the 12-element benchmark-derived reference vector. Bootstrap CIs use $B{=}10{,}000$ paired resamples (same index drawn for both system and reference vectors) with replacement over the 12 team observations ($\alpha{=}0.05$, percentile method; random seed 42). Resamples yielding NaN from a constant vector are excluded. Permutation $p$-values are two-sided with continuity correction:
\begin{equation}
p = \frac{1 + \sum_{b=1}^{B}\,\mathbb{I}\!\left(|\rho^{(b)}_{\mathrm{perm}}| \geq |\rho_{\mathrm{obs}}|\right)}{B+1}.
\end{equation}
LOO sensitivity removes one team at a time and reports the range of the resulting 11-team Spearman values.

\begin{table*}[!b]
\centering
\footnotesize
\setlength{\tabcolsep}{5pt}
\begin{tabular*}{\textwidth}{@{\extracolsep{\fill}}l r c c r@{}}
\toprule
\textbf{Backbone} & $\rho$ & \textbf{Boot 95\% CI} & \textbf{Perm $p$} & \textbf{LOO range} \\
\midrule
Qwen3.5-9B    & 0.546 & $[\text{-}0.16,\;+0.95]$ & 0.072 & $[+0.41,\;+0.74]$ \\
DeepSeek-V3   & 0.512 & $[\text{-}0.18,\;+0.93]$ & 0.090 & $[+0.37,\;+0.69]$ \\
Fin-o1-8B     & 0.507 & $[\text{-}0.21,\;+0.94]$ & 0.098 & $[+0.36,\;+0.67]$ \\
GPT-4.1       & 0.333 & $[\text{-}0.36,\;+0.80]$ & 0.287 & $[+0.19,\;+0.51]$ \\
Qwen3.5-122B  & 0.135 & $[\text{-}0.55,\;+0.76]$ & 0.671 & $[\text{-}0.03,\;+0.42]$ \\
\bottomrule
\end{tabular*}
\caption{Bootstrap and permutation uncertainty estimates for team-level Spearman $\rho$ ($n{=}12$ teams, seed 42, $B{=}10{,}000$). All CIs include zero; no permutation $p$-value is below 0.05. LOO ranges show that the positive sign is stable across team holdouts for the top four backbones. Qwen3.5-122B ($p{=}0.671$, LOO range crosses zero) shows no reliable ranking signal.}
\label{tab:uncertainty}
\end{table*}

All bootstrap CIs include zero ($n{=}12$ is too small for decisive inference), indicating that the positive point estimates should be interpreted as tendencies rather than statistically established findings. The LOO ranges for Qwen3.5-9B, DeepSeek-V3, Fin-o1-8B, and GPT-4.1 remain positive throughout; Qwen3.5-122B's LOO range includes zero, consistent with an unreliable signal at this sample size.

\end{document}